%% file: arxiv.tex
\documentclass{article}
\usepackage{iclr2027_conference,times}

\input{math_commands.tex}

\usepackage{amsmath}
\usepackage{amssymb}
\usepackage{amsthm}
\usepackage{bm}

\usepackage{algorithm}
\usepackage[noend]{algorithmic}

\usepackage{graphicx}
\usepackage{booktabs}
\usepackage{multirow}
\usepackage{enumitem}
\usepackage{subcaption}
\usepackage{xcolor}

\usepackage{tikz}
\usetikzlibrary{arrows.meta,positioning}

\usepackage{hyperref}
\usepackage{url}

\usepackage{tabularx,array}

\graphicspath{{arxiv_figures/}}

\newtheorem{proposition}{Proposition}

\newcommand{\Gspace}{\mathcal{G}}
\newcommand{\Cfeas}{\mathcal{C}}
\newcommand{\Dset}{\mathcal{D}}
\newcommand{\Mem}{\mathcal{M}}
\newcommand{\Bat}{\mathcal{B}}
\newcommand{\Sel}{\mathcal{S}}
\newcommand{\Op}{\mathcal{O}}

\newcommand{\SAsc}{\mathrm{SA}}
\newcommand{\nov}{\mathrm{nov}}
\newcommand{\sm}{\mathrm{sim}}

\newcommand{\alg}{GDA}

\title{Generator Disagreement Acquisition for Sample-Efficient Molecular Discovery}

\author{\textbf{Zakaria Shams Siam}\textsuperscript{1},
\textbf{Syed Arsalaan Nadim}\textsuperscript{2},
\textbf{Vijil Chenthamarakshan}\textsuperscript{3},\\
\textbf{Jian Kang}\textsuperscript{2},
\textbf{Raul Astudillo}\textsuperscript{2},
\textbf{Chong Liu}\textsuperscript{1}\\[0.6em]
\textsuperscript{1}University at Albany, State University of New York\\
\textsuperscript{2}Mohamed bin Zayed University of Artificial Intelligence\\
\textsuperscript{3}IBM Research
}

\iclrfinalcopy

\begin{document}

\maketitle
\pagestyle{plain}
\thispagestyle{plain}

\begin{abstract}

Goal-directed molecular design often emphasizes the best molecule
found, whereas practical discovery campaigns require multiple
promising candidates under a limited budget of expensive oracle
evaluations. In parent-conditioned search, however, a parent's
observed reward need not reflect its ability to generate valuable
offspring. This motivates selecting parents using predicted
offspring reward distributions rather than their own scores alone.
We introduce Generator Disagreement Acquisition (GDA), a closed-loop
framework that allocates oracle queries at the parent level.
GDA samples offspring from each candidate parent and combines the
mean and dispersion of their surrogate-predicted rewards to select
which parents supply candidates for oracle evaluation.
This dispersion, termed generator disagreement, measures variation in predicted rewards
across offspring rather than disagreement among predictors for a
fixed molecule. Oracle feedback updates both the surrogate and the
parent pool. We evaluate GDA on six tasks across DOCKSTRING and GEAM.
All methods start from the same 512 labeled molecules and receive
800 additional oracle evaluations. With random-forest ensembles, GDA reaches $100$ top-$1\%$ hits in all five seeds on all six tasks, with lower mean oracle burden than each tested external baseline that reaches this count. Among the compared discovery methods, GDA achieves the highest mean final top-$1\%$ hit yield on two DOCKSTRING tasks (F2 and PPAR) and one GEAM task (FA7). Holding the other GDA components fixed, the disagreement bonus adds more than $100$ hits on average on each of these three tasks, with gains in every seed. These results support parent-level acquisition
from predicted offspring distributions as a sample-efficient
strategy for identifying multiple high-scoring candidates
for downstream evaluation.
\end{abstract}

\section{Introduction}
\label{sec:intro}
Molecular discovery requires deciding which candidates should undergo an expensive evaluation. Generative methods can extend the search beyond a fixed library but their usefulness depends on what they find within the available oracle budget \citep{garciaortegon2022dockstring,gao2022pmo}. Campaigns also need several promising candidates, since properties not included in the objective can rule out an otherwise high-scoring molecule. Hit yield and oracle burden capture this need by measuring how many distinct candidates meet a reward threshold and how many evaluations are needed to find them \citep{guo2026saturn}. In ligand discovery, candidate quality depends on binding affinity, selectivity, and molecular properties relevant to further development. We study these considerations through docking-based objectives and synthetic-accessibility (SA) filtering \citep{garciaortegon2022dockstring,ertl2009sa}.

The observed reward of a parent molecule does not necessarily reflect its usefulness for generating new candidates. Parents with similar observed rewards may produce different offspring reward distributions under the same operator. Even when their offspring have comparable average rewards, one parent may offer a better chance of producing a high-reward child. Predictions across sampled offspring could therefore help assess parents before committing oracle calls. Reward feedback already guides context or parent selection in methods such as RGA, BOPRO, and TTT-Discover (Table~\ref{tab:search_signals}). We investigate whether the predicted reward distribution of a parent's unevaluated offspring provides a useful signal for this decision.

\begin{table}[t]
\caption{\textbf{GDA selects parents through predicted offspring reward distributions.} The comparison describes core search decisions in representative methods. SGPO focuses on protein fitness optimization, while TTT-Discover addresses a broader range of scientific search problems. Rows do not imply an empirical ranking.}
\label{tab:search_signals}
\centering
\small
\begin{tabularx}{\linewidth}{@{}>{\raggedright\arraybackslash}p{0.26\linewidth}
  >{\raggedright\arraybackslash}p{0.27\linewidth}
  >{\raggedright\arraybackslash}X@{}}
\toprule
\textbf{Method} & \textbf{Decision guided} & \textbf{Main reward signal} \\
\midrule
Graph GA \citep{jensen2019ga}
& Parents and population
& Evaluated molecular fitness. \\
\addlinespace[2pt]
RGA \citep{fu2022rga}
& Parents and genetic actions
& Learned target--ligand policies, updated using fitness improvements. \\
\addlinespace[2pt]
GEAM \citep{lee2024geam}
& Fragment vocabulary, assembly, and genetic search
& Goal-aware fragment scores and reward-trained assembly policies. \\
\addlinespace[2pt]
f-RAG \citep{lee2024frag}
& Retrieved fragments and genetic population
& Property-ranked fragment vocabularies and evaluated molecules. \\
\addlinespace[2pt]
Genetic GFN \citep{kim2024geneticgfn}
& Generative policy and genetic population
& Reward-ranked replay and GFlowNet learning from genetic search. \\
\addlinespace[2pt]
Augmented Memory / Saturn
\citep{guo2024augmentedmemory,guo2026saturn}
& Generative policy and replay buffer
& Evaluated rewards reused through replay and SMILES augmentation. \\
\addlinespace[2pt]
SGPO \citep{yang2025sgpo}
& Guided sequence generation
& Fitness predictors; ensemble-based adaptive guidance. \\
\addlinespace[2pt]
BOPRO \citep{agarwal2025bopro}
& Latent region and generation context
& Bayesian acquisition in latent space; nearby evaluated solutions form the prompt. \\
\addlinespace[2pt]
TTT-Discover \citep{yuksekgonul2026discover}
& Archived starting states
& Best observed child reward, reward-rank prior, and visit counts. \\
\midrule
\textbf{GDA (ours)}
& \textbf{Parents supplying oracle queries}
& \textbf{Mean and dispersion of predicted rewards across each parent's offspring.} \\
\bottomrule
\end{tabularx}
\end{table}

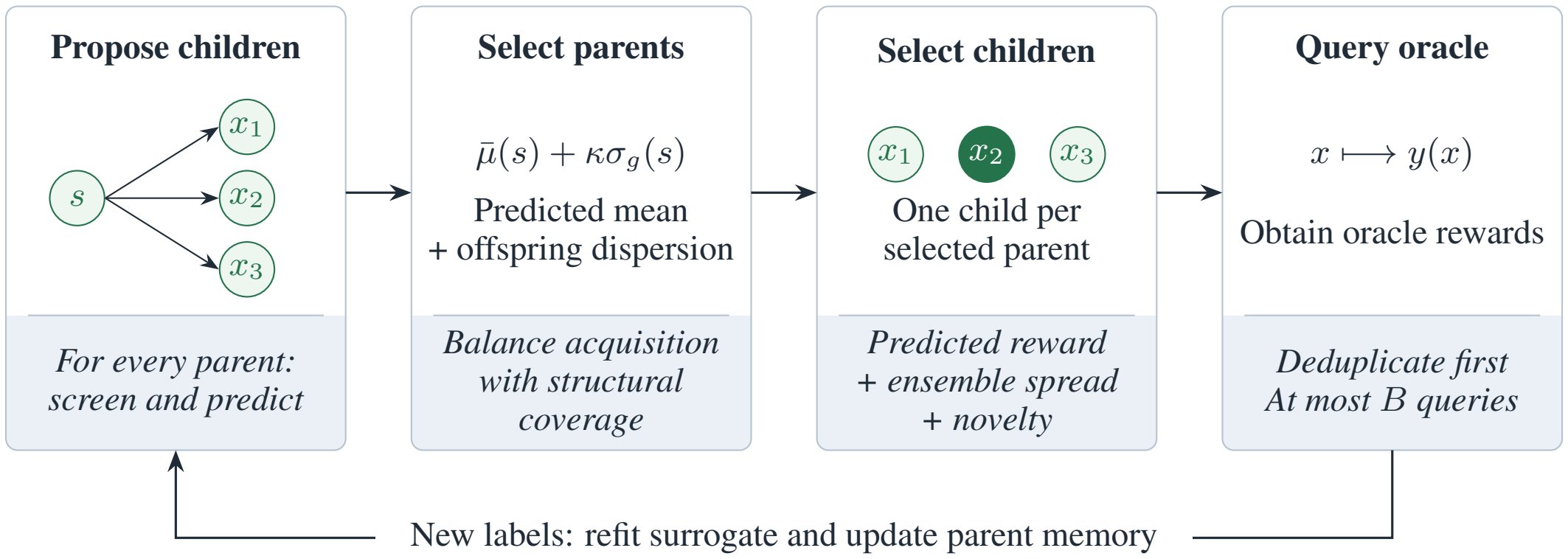
\begin{figure}[t]
\centering

\definecolor{gdaInk}{HTML}{202B38}
\definecolor{gdaPanel}{HTML}{FFFFFF}
\definecolor{gdaFooter}{HTML}{EAF0F6}
\definecolor{gdaBorder}{HTML}{B6C3D0}
\definecolor{gdaAccent}{HTML}{24734B}
\definecolor{gdaMolecule}{HTML}{EDF7EF}

\resizebox{\linewidth}{!}{%
\begin{tikzpicture}[
    x=1cm,
    y=1cm,
    font=\small,
    text=gdaInk,
    >=Stealth,
    flow/.style={
        ->, semithick, draw=gdaInk
    },
    note/.style={
        font=\footnotesize,
        text=gdaInk,
        align=center
    },
    footer/.style={
        font=\footnotesize\itshape,
        text=gdaInk,
        align=center
    },
    molecule/.style={
        circle,
        draw=gdaAccent,
        fill=gdaMolecule,
        text=gdaAccent,
        minimum size=5mm,
        inner sep=0pt
    },
    chosen/.style={
        molecule,
        draw=gdaAccent,
        fill=gdaAccent,
        text=white,
        semithick
    }
]

\foreach \panelX in {0,3.7,7.4,11.1} {
    \fill[gdaPanel,rounded corners=3pt]
        (\panelX,-2.05) rectangle +(3.1,4.05);

    \begin{scope}
        \clip[rounded corners=3pt]
            (\panelX,-2.05) rectangle +(3.1,4.05);
        \fill[gdaFooter]
            (\panelX,-2.05) rectangle (\panelX+3.1,-0.82);
    \end{scope}

    \draw[gdaBorder,rounded corners=3pt]
        (\panelX,-2.05) rectangle +(3.1,4.05);

    \draw[gdaBorder,thin]
        (\panelX+0.20,-0.82) -- (\panelX+2.90,-0.82);
}

\node[font=\small\bfseries] at (1.55,1.60)
    {Propose children};
\node[font=\small\bfseries] at (5.25,1.60)
    {Select parents};
\node[font=\small\bfseries] at (8.95,1.60)
    {Select children};
\node[font=\small\bfseries] at (12.65,1.60)
    {Query oracle};

\node[molecule] (p)  at (0.65,0.25)  {$s$};
\node[molecule] (x1) at (2.20,0.90)  {$x_1$};
\node[molecule] (x2) at (2.20,0.25)  {$x_2$};
\node[molecule] (x3) at (2.20,-0.40) {$x_3$};

\foreach \childNode in {x1,x2,x3}
    \draw[flow,thin] (p.east) -- (\childNode.west);

\node[footer] at (1.55,-1.44)
    {For every parent:\\screen and predict};

\node at (5.25,0.65)
    {$\bar\mu(s)+\kappa\sigma_g(s)$};

\node[note] at (5.25,-0.06)
    {Predicted mean\\+ offspring dispersion};

\node[footer] at (5.25,-1.44)
    {Balance acquisition\\with structural\\coverage};

\node[molecule] at (8.12,0.65) {$x_1$};
\node[chosen]   at (8.95,0.65) {$x_2$};
\node[molecule] at (9.78,0.65) {$x_3$};

\node[note] at (8.95,-0.06)
    {One child per\\selected parent};

\node[footer] at (8.95,-1.44)
    {Predicted reward\\+ ensemble spread\\+ novelty};

\node at (12.65,0.65)
    {$x\longmapsto y(x)$};

\node[note] at (12.65,-0.06)
    {Obtain oracle rewards};

\node[footer] at (12.65,-1.44)
    {Deduplicate first\\At most $B$ queries};

\foreach \startX/\endX in {3.1/3.7,6.8/7.4,10.5/11.1}
    \draw[flow] (\startX,0.30) -- (\endX,0.30);

\draw[flow]
    (12.65,-2.05) -- (12.65,-2.85)
    -- (1.55,-2.85) -- (1.55,-2.05);

\node[note,fill=white,inner xsep=9pt] at (7.1,-2.85)
    {New labels: refit surrogate and update parent memory};

\end{tikzpicture}%
}

\caption{\textbf{One round of Generator Disagreement Acquisition.}
For each parent, GDA screens the proposed offspring and uses the surrogate to score the survivors. Parent acquisition combines the mean and dispersion of predicted offspring rewards, with $\kappa$ weighting the dispersion term in \eqref{eq:startscore}; structural coverage also guides parent selection.
One child per selected parent is chosen using predicted reward, ensemble
spread, and novelty. The selected child is shown in solid green.
After deduplication and truncation to the remaining budget, at most $B$
molecules receive oracle evaluations. The new labels update the surrogate
and parent memory for the next round.}
\label{fig:gda_overview}
\end{figure}

We introduce \emph{Generator Disagreement Acquisition} (GDA), a family of parent-level acquisition methods that uses this distribution. At each round, offspring from every parent in memory are generated, screened, and scored by a surrogate. GDA combines the mean and dispersion of their predicted rewards to select parents. We call the dispersion \emph{generator disagreement}: it measures variation across offspring of one parent-conditioned operator, which is distinct from ensemble uncertainty about a fixed molecule. Predicted reward, ensemble spread, and novelty then guide child selection. Oracle feedback updates the surrogate and parent memory (Figure~\ref{fig:gda_overview}).
The same acquisition rule accommodates different parent-conditioned operators and surrogates. We evaluate GDA across proposal operators based on Graph GA and fragment recombination, and examine how its performance varies between random-forest and graph-neural-network surrogates. GDA requires samples from the operator, without needing its gradients or likelihood.
Our contributions are:
\begin{itemize}[leftmargin=*, itemsep=0pt, topsep=2pt]
\item \textbf{Acquisition from predicted offspring distributions.} We introduce generator disagreement for parent selection and use a standard sub-Gaussian bound on the expected best predicted offspring reward to motivate the $\sqrt{2\log K}$ exploration scaling. The empirical acquisition score is distinguished from this population bound.
\item \textbf{A family of closed-loop discovery methods in molecular graph space.} We connect acquisition from screened offspring distributions to child selection, structural coverage, and descendant-informed memory updates. The resulting search supports different parent-conditioned proposal operators under a shared acquisition rule, without requiring continuous latent-space optimization.
\item \textbf{An empirical analysis of parent-level acquisition.} We compare GDA with pooled candidate selection and alternative parent-selection rules across DOCKSTRING and GEAM. GDA improves mean top-$1\%$ hit yield over pooled selection on all three DOCKSTRING tasks with both surrogate families, with larger relative gains for graph neural network ensembles than for random forest ensembles. On all three GEAM tasks, GDA with random forest ensembles improves mean top-$1\%$ and top-$5\%$ hit yields over GA+screen.
\end{itemize}

\section{Related Work} 
\label{sec:related}
\noindent\textbf{Evolutionary and fragment-based search.} 
Graph GA remains a competitive molecular optimizer \citep{jensen2019ga,tripp2023ga}. Subsequent methods learn how to guide the search: RGA learns policies for choosing parents and genetic actions \citep{fu2022rga}, whereas Genetic GFN trains a generative policy on molecules produced by genetic search \citep{kim2024geneticgfn}. GEAM and f-RAG adapt fragment vocabularies and generation \citep{lee2024geam,lee2024frag}. Our fragment operator uses the rules of Breaking of Retrosynthetically Interesting Chemical Substructures (BRICS) \citep{degen2008brics}. GDA compares parents through their predicted offspring rewards.

\noindent\textbf{Generation with limited feedback.}
REINVENT adapts a molecular language model using reward feedback \citep{olivecrona2017reinvent}. Augmented Memory uses experience replay and randomized SMILES to learn repeatedly from previously evaluated molecules \citep{guo2024augmentedmemory}. Saturn combines this training strategy with a Mamba-based molecular generator \citep{guo2026saturn}. Saturn also studies an optional GA on its replay buffer. SGPO examines adaptive guidance for protein generation \citep{yang2025sgpo}, and SEIKO uses reward and uncertainty estimates to fine-tune diffusion models \citep{uehara2024feedback}. GDA guides search through parent selection without requiring generator-weight updates.

\noindent\textbf{Acquisition and generation context.}
Bayesian acquisition uses predicted value and uncertainty to guide evaluations \citep{srinivas2010gpucb}. BOPRO applies acquisition in latent space to select generation contexts \citep{agarwal2025bopro}. TTT-Discover selects starting states using observed child rewards and visit counts \citep{yuksekgonul2026discover}. GDA evaluates parents using predicted reward variation across unqueried offspring, which differs from uncertainty about one candidate or evidence from past expansions.

\noindent\textbf{Selection from predicted offspring.} PopVar predicts progeny performance through simulation and genomic prediction \citep{mohammadi2015popvar}, while \citet{osthushenrich2017crossing} use expected progeny means and variances to select crossing partners. GDA connects this distributional view of parental value to molecular search by coordinating acquisition from screened offspring, individual oracle queries, and adaptive parent memory. Its empirical value is tested against maximum and top-$k$ parent scores.

\noindent\textbf{Feasibility and evaluation.}
We use the synthetic accessibility (SA) score \citep{ertl2009sa} as an inexpensive filter based on molecular structure before oracle evaluation. Retrosynthetic optimization \citep{guo2025synthesizability} and pathway generation with PrexSyn \citep{luo2025prexsyn} provide complementary approaches that assess feasibility through explicit synthesis routes. PMO emphasizes sample efficiency under limited oracle budgets \citep{gao2022pmo}, while Saturn uses hit yield and oracle burden to assess discovery performance \citep{guo2026saturn}. Molecular generation can produce candidates outside the corpus, extending the search beyond screening a fixed library \citep{thomas2026gvs}. Top-$1\%$ hit status is determined by reward, while corpus novelty indicates whether a molecule is absent from the corpus.

\section{Method} 
\label{sec:method}
Our proposed Generator Disagreement Acquisition (GDA) method selects parent molecules according to the predicted rewards of their offspring. Algorithm~\ref{alg:gda} summarizes the procedure. Starting from an initially labelled set, we fit a surrogate and initialize a parent pool. At each round, we generate and screen offspring from every parent in the pool, then use the mean and dispersion of their predicted rewards to guide parent selection. We select one offspring from each chosen parent and evaluate the resulting batch after removing duplicates and accounting for the remaining oracle budget. The new labels update both the surrogate and the parent pool. We repeat this process until the oracle budget is exhausted. The following subsections formulate the problem and describe each component.

\begin{algorithm}[t]
\caption{Generator Disagreement Acquisition}
\label{alg:gda}
\begin{algorithmic}[1]
\STATE \textbf{Input:} $\Dset_0$, operator $\Op$, online budget $L$, batch limit $B$, rollouts $K$, memory size $J$
\STATE Fit $F_0$ on $\Dset_0$; initialize $\Mem_0$ using observed rewards and \eqref{eq:coverage}; set $t=1$
\WHILE{$\sum_{u=1}^{t-1}|\Bat_u|<L$}
  \FOR{each $s\in\Mem_{t-1}$}
    \STATE Propose up to $K$ valid children within the attempt limit; screen to obtain $\mathcal R_t(s)$
    \STATE If survivors remain, predict rewards and compute $A_t(s)$ using \eqref{eq:sigmag}--\eqref{eq:startscore}
  \ENDFOR
  \STATE Select up to $B$ eligible parents greedily using \eqref{eq:coverage}
  \STATE Choose one child per selected parent using \eqref{eq:childacq}; remove duplicate finalists
  \STATE Truncate to the remaining budget, query $\Bat_t$, and append its labels to $\Dset_{t-1}$
  \STATE Refit $F_t$ on $\Dset_t$; rebuild $\Mem_t$ using \eqref{eq:quality}--\eqref{eq:memory}; increment $t$
\ENDWHILE
\STATE \textbf{Return:} the evaluated molecules and their oracle rewards
\end{algorithmic}
\end{algorithm}

\subsection{Problem Formulation}
\label{sec:problem}
Let $\Gspace$ denote the set of connected, neutral molecular graphs over a fixed atom and bond vocabulary, and let $y:\Gspace\to\mathbb R$ be an expensive oracle reward, with larger values preferred. For example, $y$ is the negative of the task's docking-based objective for DOCKSTRING. Every method starts with the same labelled set $\Dset_0$ of size $n_0$ and receives an online budget of $L$ additional evaluations. At round $t$, it queries a batch $\Bat_t$ of at most $B$ previously unqueried molecules and updates $\Dset_t=\Dset_{t-1}\cup\{(x,y(x)):x\in\Bat_t\}$. $\mathcal X_t$ represents the molecular identities in $\Dset_t$. The campaign stops when $\sum_t|\Bat_t|=L$.

We evaluate discovery using hit yield and oracle burden, following \citet{guo2026saturn}, with corpus quantiles as reward thresholds. Let $\tau_q$ denote the $q$-quantile of rewards over the task corpus. Hit yield counts distinct newly evaluated molecules whose rewards meet or exceed this threshold:
\begin{equation}
\mathrm{HY}_q(t)= \left|\left\{x\in\mathcal X_t\setminus\mathcal X_0: y(x)\ge\tau_q\right\}\right|, \qquad q\in\{0.99,0.95\}.
\label{eq:hy}
\end{equation}
The highest-scoring $1\%$ of each task's corpus is withheld from the initially visible partitions, so top-$1\%$ hits measure discovery beyond the visible reward ceiling. A hit may be a rediscovered held-out molecule or a molecule absent from the corpus. This split does not make every top-$5\%$ molecule unavailable initially. For a requested number of hits $n$, oracle burden is the cumulative evaluation count at the first completed batch reaching that milestone, where $c_t=n_0+\sum_{u=1}^{t}|\mathcal B_u|$:
\begin{equation}
\mathrm{OB}_q@n=\min\{c_t:\mathrm{HY}_q(t)\ge n\}.
\label{eq:ob}
\end{equation}
We set this quantity to $+\infty$ if the requested number of hits is not reached. We additionally report best-so-far reward and top-$10$ and top-$20$ mean rewards. Appendix~\ref{app:metrics} defines these measures and the structural diversity and synthetic accessibility metrics.

\subsection{Generating and screening offspring}
\label{sec:operator}
GDA maintains a memory $\Mem_{t-1}\subseteq\mathcal X_{t-1}$ containing at most $J$ parents and a surrogate fitted using $\Dset_{t-1}$. A parent-conditioned proposal operator $\Op_t(\cdot\mid s)$ generates candidates from $s\in\Mem_{t-1}$. The index $t$ in $\Op_t$ indicates that the proposal distribution may depend on the current memory and generation history. Our main operator uses Graph GA crossover and mutation \citep{jensen2019ga,tripp2023ga}. A BRICS fragment-recombination operator \citep{degen2008brics} provides an alternative implementation. GDA requires this sampling interface, rather than a specific operator architecture. Operator details and parent context are given in Appendix~\ref{app:context}.

For each parent, we attempt to collect $K$ distinct, structurally valid proposals. We then exclude previously queried molecules and apply the SA filter \citep{ertl2009sa}. The surviving set is $\mathcal R_t(s)\subseteq\Cfeas\setminus\mathcal X_{t-1}$, where $\Cfeas=\{x\in\Gspace:\SAsc(x)\le\tau_{\SAsc}\}$. Let $n_t(s)=|\mathcal R_t(s)|\le K$. Screening can reduce $n_t(s)$ even when the operator returns $K$ valid proposals. Parents with no survivors are not eligible. All parents are sampled before parent selection.

\subsection{Generator disagreement acquisition}
\label{sec:disagreement}
For each surviving child $x$, the ensemble $F_{t-1}=\{f_{t-1,j}\}_{j=1}^m$ returns the predictive mean $\mu_{t-1}(x)=m^{-1}\sum_j f_{t-1,j}(x)$ and the sample standard deviation $\sigma_{r,t-1}(x)$ across members. This ensemble spread is an uncertainty proxy at one molecule. In contrast, generator disagreement measures variation in predicted mean rewards across different offspring of one parent. For $\mathcal R_t(s)=\{x_{s,1},\ldots,x_{s,n}\}$, with $n=n_t(s)>0$, we define
\begin{equation}
\bar\mu_{t-1}(s)=\frac1n\sum_{k=1}^{n}\mu_{t-1}(x_{s,k}),\qquad\sigma_{g,t-1}(s)=\left[\frac1{n-1}\sum_{k=1}^{n}\bigl(\mu_{t-1}(x_{s,k})-\bar\mu_{t-1}(s)\bigr)^2\right]^{1/2}.
\label{eq:sigmag}
\end{equation}
We set $\sigma_{g,t-1}(s)=0$ when $n=1$. GDA assigns the parent acquisition score
\begin{equation}
A_t(s)=\bar\mu_{t-1}(s)+\kappa\,\sigma_{g,t-1}(s), \qquad \kappa=c\sqrt{2\log K}.
\label{eq:startscore}
\end{equation}
The mean favors parents whose offspring are predicted to have high rewards. The spread favors parents whose offspring include a wider range of predicted rewards. Both quantities rely on the parent, the operator, and the current surrogate. Generator disagreement is therefore different from disagreement between generators, from the parent's own reward, and from $\sigma_r$ at a fixed child. Throughout the paper, $\log$ denotes the natural logarithm.

\noindent\textbf{Motivation for the dispersion bonus.}
Since each selected parent supplies at most one oracle query, high reward offspring can be useful even when their parent also produces weaker candidates. The following standard maximal inequality motivates a mean plus dispersion score.

\begin{proposition}[Expected maximum of predicted offspring rewards]
\label{prop:optimism}
Condition on the search history and a fixed surrogate. Let $K\ge1$ be an integer and $v_s\ge0$. Suppose $V_1,\ldots,V_K$ have common mean $m_s$ and satisfy $\mathbb E[e^{\lambda(V_k-m_s)}]\le e^{\lambda^2v_s^2/2}$ for all $\lambda\in\mathbb R$. Then $\mathbb E[\max_{k\le K}V_k]\le m_s+v_s\sqrt{2\log K}$. 
\end{proposition}

The proof and its scope are given in Appendix~\ref{app:proofs}. The population tail parameter $v_s$ does not need to equal the standard deviation, and its empirical replacement in \eqref{eq:startscore} is not a certified upper bound. We use the inequality to motivate the dependence on $K$. The coefficient uses the configured $K$ even when fewer children survive screening. At $c=0$, the score is the mean predicted offspring reward. It does not reduce to the parent's observed fitness. GDA summarizes predicted offspring rewards but does not directly optimize hit yield or guarantee improvement in oracle rewards.

\subsection{Parent and child selection} 
\label{sec:selection}
\noindent\textbf{Parent batch.} 
To combine acquisition value with representation of the memory, we define
\begin{equation}
\Phi_U(S;v)=\zeta\sum_{s\in S}v(s) +(1-\zeta)\sum_{u\in U}\max_{s\in S}\sm(u,s), \qquad \max_{s\in\varnothing}\sm(u,s):=0,
\label{eq:coverage}
\end{equation}
where $\sm$ is Tanimoto similarity between Morgan fingerprints and $\zeta\in[0,1]$. Starting from the empty set, we repeatedly add the eligible parent with largest marginal gain in $\Phi_{\Mem_{t-1}}(S;A_t)$, until $B$ parents are selected or none remain. This gives $\Sel_t$. The coverage term has diminishing returns when several selected parents represent the same part of the memory. The objective is submodular: the usual greedy $(1-1/e)$ guarantee applies when its quality scores are nonnegative \citep{nemhauser1978}. Signed scores and the precise greedy rule are discussed in Appendix~\ref{app:selection}.

\noindent\textbf{Child selection.}
For each $s\in\Sel_t$, we select the child in $\mathcal R_t(s)$ maximizing
\begin{equation}
\begin{aligned} 
a_t(x) &= \mu_{t-1}(x) + \beta_t\sigma_{r,t-1}(x) + \gamma_t\nov_t(x),\\ \beta_t &= \sqrt{2\log\max\{N_t,1\}}, \qquad N_t=\sum_{s\in\Mem_{t-1}}n_t(s), 
\end{aligned}
\label{eq:childacq}
\end{equation}
where $\nov_t(x)=1-\max_{x'\in\mathcal X_{t-1}}\sm(x,x')$ rewards distance from previously evaluated molecules. We set $\gamma_t=\tilde\gamma\,\operatorname{med}(\sigma_r)/ \operatorname{med}(\nov_t)$, with medians taken over the surviving offspring of the selected parents. The ratio scales the novelty bonus relative to ensemble spread, while $\tilde\gamma$ controls its strength. To avoid division by a near-zero value, we set $\gamma_t=0$ when the novelty median is at most a numerical tolerance $\varepsilon_{\mathrm{nov}}$. We use ensemble spread as an uncertainty proxy for child selection in \eqref{eq:childacq}. The score ranks candidates but is not interpreted as a calibrated confidence bound. Duplicate finalists are removed without adding replacement candidates before querying the batch. Thus, $\sigma_g$ guides which parents supply queries, while $\sigma_r$ and novelty help choose their children.

\subsection{Updating the memory and surrogate} 
\label{sec:memory}
After evaluating $\Bat_t$, we refit the surrogate using $\Dset_t$ and construct memory candidates $\mathcal K_t=\Mem_{t-1}\cup\Bat_t$. Let $\mathcal L_t(s)$ contain all labelled molecules directly generated from $s$ by round $t$. A molecule generated from several parents contributes to each parent's record. We define
\begin{equation}
q_t(s)=\max\bigl(\{y(s)\}\cup\{y(x):x\in\mathcal L_t(s)\}\bigr),
\label{eq:quality}
\end{equation}
so a parent retains its own reward even before it produces a labelled child. Using the same marginal-gain rule and the same $\zeta$ as for the parent batch, we set
\begin{equation}
\Mem_t=\operatorname{Greedy}_{\min\{J,|\mathcal K_t|\}} \bigl(\Phi_{\mathcal K_t}(\cdot;q_t)\bigr).
\label{eq:memory}
\end{equation}
Initialization applies this rule to $\mathcal X_0$ with $q_0(s)=y(s)$. Memory quality is based on observed rewards, whereas parent acquisition uses predicted offspring rewards. Each round scores at most $JK$ surviving offspring and selects at most $B$ molecules for oracle evaluation.

\section{Experiments}
\label{sec:experiments}

We design our experiments around the following three research questions (RQs):
\begin{itemize}[leftmargin=*,itemsep=1pt,topsep=2pt]
\item \textbf{RQ1}: Does GDA find more high value molecules within a fixed oracle budget than alternative parent selection rules and pooled candidate selection?
\item \textbf{RQ2}: How much does the disagreement bonus contribute when the other components of GDA are held fixed?
\item \textbf{RQ3}: How does the benefit change with the surrogate family? 
\end{itemize}

\subsection{Setup}\label{sec:setup}

\textbf{Benchmarks.} We retain the published objectives of \textsc{dockstring} \citep{garciaortegon2022dockstring} and GEAM \citep{lee2024geam}. DOCKSTRING adds a quantitative estimate of drug-likeness (QED) penalty to AutoDock Vina scores for F2 affinity, joint affinity across three PPAR subtypes, and JAK2/LCK selectivity. GEAM combines QuickVina2 docking scores, QED, and SA multiplicatively for PARP1, BRAF, and FA7.

\textbf{Data and splitting.} We use structurally filtered, deduplicated DOCKSTRING and ZINC250k (GEAM) corpora. Both follow the hidden-top-$1\%$ protocol, with a shared initial labelled set $D_0$ drawn from an initialization pool. GEAM initialization and online labels come from QuickVina2 docking. Hit thresholds use task-corpus reward quantiles for DOCKSTRING and ZINC250k reference reward quantiles for GEAM, solely for evaluation. Full objectives, docking settings, corpus sizes, and partition details appear in Appendix~\ref{app:protocol}.

\textbf{Protocol.} We compare using a cap of $1{,}312$ cumulative evaluations: $512$ shared initial labels and up to $800$ additional queries, in batches of at most eight. All methods share initialization, feasibility screening and evaluation thresholds. Results are means $\pm$ standard errors over five matched seeds.

\textbf{Baselines.} Pooled children selects the top batch from all deduplicated surviving offspring without parent acquisition. GA+screen samples parents by mean predicted offspring reward, omitting generator disagreement, then applies GDA's child-acquisition rule. Both share GDA's proposal operator and surrogate but use quality-only memory updates. These comparisons evaluate complete search policies. External baselines are Graph GA \citep{jensen2019ga,brown2019guacamol}, REINVENT \citep{olivecrona2017reinvent}, Augmented Memory \citep{guo2024augmentedmemory}, Saturn \citep{guo2026saturn}, GEAM \citep{lee2024geam}, and GenMol \citep{lee2025genmol}. Sequential restart resets the screened-GA parent memory every $12$ rounds while retaining labels and the surrogate. Random samples the visible pretraining partition. Implementation adaptations and restart details appear in Appendix~\ref{app:protocol}. Surrogates are random-forest (RF) ensembles except in RQ3.

\subsection{RQ1: Discovery under a fixed budget} \label{sec:rq1}
\begin{figure}[t]
\centering
\includegraphics[width=\textwidth]{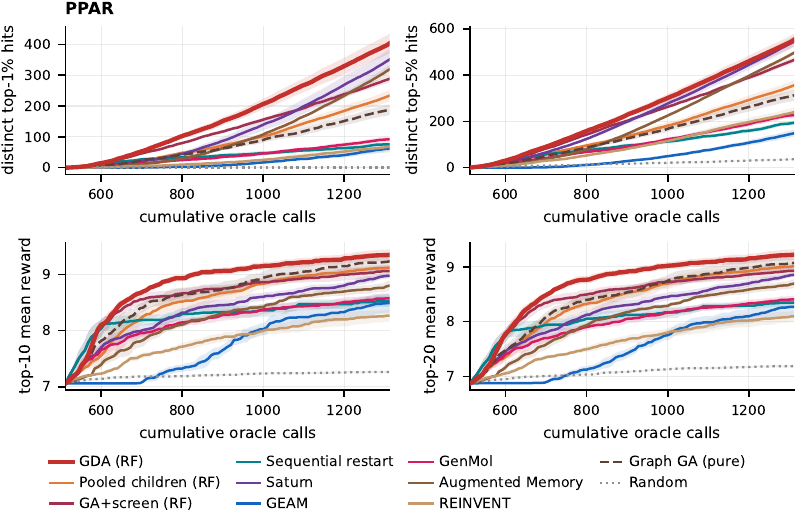}
\caption{PPAR: hit yield at two thresholds and running top-$10$ and top-$20$ mean reward. The horizontal axis starts at $512$ cumulative oracle calls, including the shared initialization followed by online evaluations. Hit counts include only online queries, whereas top-$10$ and top-$20$ mean rewards include both the initial molecules and subsequent evaluations. Shading shows standard errors across five seeds.}
\label{fig:ppar-main}
\end{figure}

\textbf{Oracle burden.} GDA reaches $100$ distinct top-$1\%$ hits in every seed on all six tasks. Its mean oracle burden is lower than that of each external baseline that reaches this count (Table~\ref{tab:ob100-main}). Saturn achieves higher final mean hit yield on JAK2, BRAF, and PARP1, but GDA reaches $100$ hits sooner on each. The full burden tables include smaller hit counts (Appendix~\ref{app:ob1}), and the recorded budget profiles are discussed in Appendix~\ref{app:budget-profiles}.

\begin{table}[t]
\centering\small
\setlength{\tabcolsep}{4pt}
\caption{Cumulative oracle calls to reach $100$ distinct top-$1\%$ hits
(lower is better), including initialization. Means use successful seeds.
Superscripts give the number of successful seeds when fewer than five do.
A dash means none succeed. Random never reaches this count and is omitted.
Bold identifies GDA. Full burdens are in
Appendix~\ref{app:ob1}.}
\label{tab:ob100-main}
\begin{tabular}{lrrrrrr}
\toprule
& \multicolumn{3}{c}{DOCKSTRING} & \multicolumn{3}{c}{GEAM} \\
\cmidrule(lr){2-4}\cmidrule(lr){5-7}
Method & F2 & JAK2 & PPAR & FA7 & BRAF & PARP1 \\
\midrule
\textbf{GDA} & \textbf{810} & \textbf{1050} & \textbf{807} & \textbf{751} & \textbf{721} & \textbf{806} \\
Pooled children & 826 & 1063 & 991 & 824 & 754 & 925 \\
GA+screen & 973 & 1173$^{3}$ & 857 & 853 & 802 & 863 \\
Sequential restart & -- & -- & -- & 1069 & 909 & 1179 \\
Saturn & 1014 & 1072 & 942 & 861 & 814 & 875 \\
Augmented Memory & 1118 & 1194$^{4}$ & 987 & 902 & 824 & 928 \\
REINVENT & -- & -- & 1280$^{1}$ & 1272$^{1}$ & 1192$^{1}$ & 1228$^{2}$ \\
Graph GA & 1172$^{2}$ & 1304$^{2}$ & 1054 & 1182 & 960 & 1090 \\
GEAM method & -- & -- & -- & -- & -- & -- \\
GenMol & -- & -- & 1256$^{2}$ & -- & 1240$^{3}$ & -- \\
\bottomrule
\end{tabular}
\end{table}

\textbf{Final yield.} Among the discovery methods compared in Figure~\ref{fig:ppar-main} and Appendix~\ref{app:per-task}, GDA has the highest mean final top-$1\%$ hit yield on F2, PPAR, and FA7. On PPAR, it finds $404\pm32$ hits versus $234\pm19$ for Pooled children, a paired gain of $169.8\pm33.6$ with improvements in every seed. GDA exceeds GA+screen on all six tasks and sequential restart on every task. These whole-policy comparisons complement the controlled parent-score tests in Section~\ref{sec:rq2}.

\textbf{Structural breadth.} Table~\ref{tab:scaffold-yield} counts distinct scaffolds among the hits. GDA has higher mean scaffold-level hit yield than Saturn and Augmented Memory on PPAR and FA7. Its F2 mean is close to Saturn's, with substantial seed variation. The two baselines provide greater scaffold breadth on JAK2, BRAF, and PARP1. Thus, accumulating hits efficiently does not necessarily yield the broadest structural coverage. Per-seed counts and internal diversity appear in Appendix~\ref{app:structural-detail}.

\begin{table}[t]
\centering
\small
\setlength{\tabcolsep}{4pt}
\caption{Scaffold-level hit yield: distinct Bemis--Murcko scaffolds among each
run's top-$1\%$ hits, mean $\pm$ standard error over five matched seeds. Counts
are comparable within a row only, since each task uses its own corpus
threshold. This differs from the top-$100$ scaffold count in
Table~\ref{tab:app-operator-differences}, which is taken over a fixed-size set.}
\label{tab:scaffold-yield}
\begin{tabular}{lccc}
\toprule
Task & \textbf{GDA (ours)} & Saturn & Augmented Memory \\
\midrule
F2    & $171.4\pm62.0$  & $175.4\pm4.8$  & $149.4\pm20.1$ \\
JAK2  & $54.0\pm11.5$   & $110.8\pm7.9$  & $77.8\pm5.6$ \\
PPAR  & $257.6\pm43.0$  & $195.0\pm20.3$ & $184.4\pm34.1$ \\
\midrule
FA7   & $281.0\pm108.7$ & $144.0\pm12.5$ & $93.4\pm9.9$ \\
BRAF  & $116.2\pm26.0$  & $235.0\pm11.9$ & $181.8\pm9.8$ \\
PARP1 & $117.2\pm29.3$  & $196.8\pm12.1$ & $201.0\pm20.0$ \\
\bottomrule
\end{tabular}
\end{table}

\subsection{RQ2: What the disagreement term contributes} \label{sec:rq2}
\begin{figure}[t]
\centering
\includegraphics[width=\textwidth]{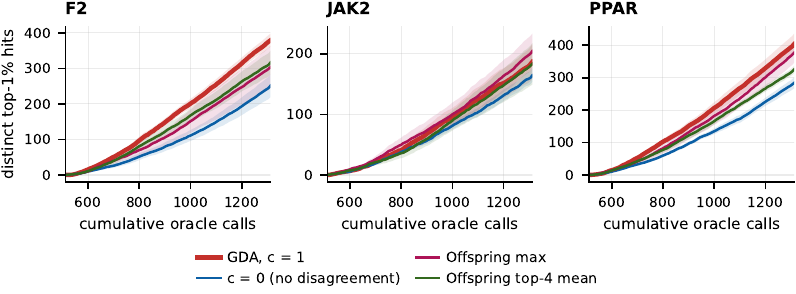}
\par
\includegraphics[width=0.887\textwidth]{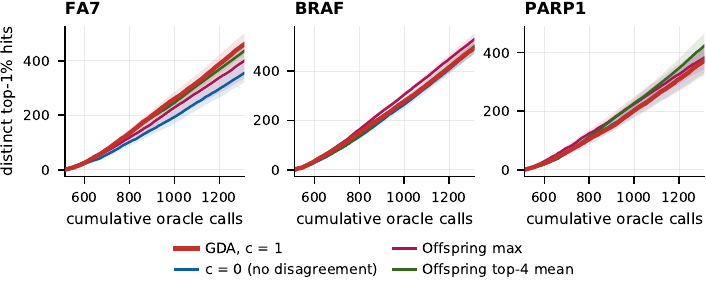}
\caption{Parent-score controls on DOCKSTRING (top) and GEAM (bottom): GDA, mean-only acquisition ($c=0$), the maximum predicted offspring reward, and the top-$4$ mean. All retain GDA's generation, screening, coverage, child-selection, and memory-update rules. Curves show distinct online top-$1\%$ hits against cumulative oracle calls. Shading shows standard errors over five seeds.}
\label{fig:c0}
\end{figure}

To isolate the disagreement bonus, we set $c=0$ while retaining GDA's generation, screening, coverage, child selection, and memory-update rule. We also replace only the parent score with the largest predicted offspring reward (Offspring max) or the mean of the four largest predictions (Top-$4$ mean), using all survivors if fewer than four remain (Figure~\ref{fig:c0}).

Retaining disagreement increases mean top-$1\%$ hit yield by $127.8\pm31.7$ on F2, $119.6\pm40.3$ on PPAR, and $106.0\pm34.5$ on FA7, with gains in all five seeds on each task. Paired gains are $22.4\pm37.6$ on JAK2, $0.2\pm24.3$ on BRAF, and $2.6\pm66.9$ on PARP1, favoring GDA in three, two, and three seeds, respectively. These controlled comparisons establish the contribution of disagreement within GDA. Pooled children also changes the memory rule, so its comparison does not isolate acquisition alone.

Among GDA, Offspring max, and Top-$4$ mean, GDA has the highest mean final yield on F2, PPAR, and FA7. Offspring max leads on JAK2 and BRAF, and Top-$4$ mean leads on PARP1. On PPAR, GDA's paired gain over Top-$4$ mean is $78.4\pm24.4$ hits, positive in every seed. The expected-maximum bound motivates the exploration scaling but does not establish superiority over these empirical scores. Paired comparisons and the position of selected children within their parents' predicted reward distributions appear in Appendix~\ref{app:parent-diagnostics}.

\subsection{RQ3: Dependence on the surrogate} \label{sec:rq3}
\begin{figure}[t]
\centering
\includegraphics[width=\textwidth]{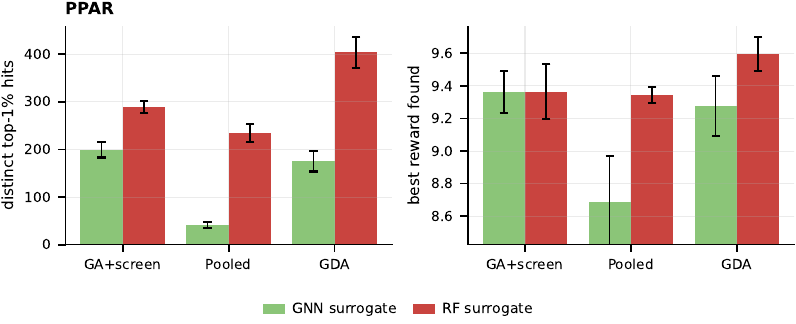}
\caption{Acquisition comparisons with GNN and RF ensembles on PPAR. The best reward panel uses a truncated $y$-axis to make differences among methods visible.}
\label{fig:surrogate}
\end{figure}

Generator disagreement relies on the surrogate's predicted rewards. We compare GDA, Pooled children and GA+screen with two surrogate families: ensembles of random forests over Morgan fingerprints and ensembles of graph neural networks (GNN) (Figure~\ref{fig:surrogate}; the other tasks are in Appendix~\ref{app:per-task}).

GDA has the highest mean hit yield in five of the six task--surrogate combinations. On PPAR with the GNN surrogate, GA+screen has a numerically slightly higher mean hit yield, although the standard-error bars overlap. GDA exceeds Pooled children in all six combinations. RF ensembles yield more hits than GNN ensembles for every matched task and acquisition rule. Limited labels may favor RF's fixed Morgan representation, whereas the tested GNN must also learn its representation. Prediction errors affect both candidate rankings and offspring statistics. The two surrogates visit different molecules, so their observed offspring dispersion cannot directly compare predictive accuracy. Testing errors on a common molecule set would help assess this explanation.

\subsection{Ablations}\label{sec:ablations}
\textbf{Proposal operator.} Replacing Graph GA with BRICS fragment recombination leaves GDA's acquisition rule unchanged while changing the offspring distribution. On F2 and JAK2, the fragment operator increases internal diversity and scaffold count and reduces the mean SA score by $0.97$ and $0.59$, respectively, while producing fewer hits (Appendix~\ref{app:operator}).

\textbf{Feasibility filtering.} Proposals that fail the SA cutoff are rejected before oracle evaluation. On F2, tightening the cutoff lowers the SA scores of queried molecules but also reduces hit yield and increases the calls needed for $100$ hits (Appendix~\ref{app:sa}). This quantifies the cost of stricter filtering under the tested settings.

\textbf{Sensitivity.} Appendix~\ref{app:sensitivity} reports sweeps of $c$ and $\zeta$ and distinguishes tested settings from formula-defined coefficients and fixed computational choices.

\section{Conclusion}
\label{sec:conclusion}
We introduced GDA, a parent-level acquisition method that uses the mean and dispersion of predicted offspring rewards to guide molecular discovery. Across six tasks, GDA reaches $100$ top-$1\%$ hits with lower mean oracle burden than each tested external baseline that reaches this count. Controlled ablations show that disagreement improves discovery on several tasks, while maximum and top-$k$ scores remain competitive alternatives. Surrogate, proposal, and feasibility choices affect the observed gains. Together, these findings support predicted offspring distributions as a useful basis for parent selection under limited oracle budgets. Efficient hit accumulation can accompany structural concentration, and GDA does not consistently provide the broadest scaffold coverage. The experiments use a fixed initialization size and computational rewards, and do not establish sensitivity to every setting or experimental activity of the generated molecules. Future work could extend GDA to learned parent-conditioned generators and experimentally evaluate promising candidates identified by the search.

\section*{Acknowledgment}

Z.S.S. and C.L. were partially supported by the SUNY-UAlbany CEAIS Seed Grant (1201104-1-102522) and the SUNY AI Platform Research Award (2026).

\bibliographystyle{iclr2027_conference}
\bibliography{references}

\newpage
\appendix

\section{Expected maximum and the empirical acquisition score} \label{app:proofs}
\paragraph{Proof of Proposition~\ref{prop:optimism}.}
Fix the search history, surrogate and parent. Let $K\ge1$ be an integer and $v_s\ge0$. The variables $V_k$ are predicted offspring rewards with common conditional mean $m_s$ and the moment generating function bound in the proposition. For any $\lambda>0$, Jensen's inequality gives
\[ \exp\!\left(\lambda\left[\mathbb E\max_{k\le K}V_k-m_s\right]\right) \le \mathbb E\exp\!\left(\lambda\max_{k\le K}(V_k-m_s)\right) \le \sum_{k=1}^{K}\mathbb E e^{\lambda(V_k-m_s)} \le K e^{\lambda^2v_s^2/2}. \]
Taking natural logarithms and dividing by $\lambda$ yields
\[ \mathbb E\max_{k\le K}V_k \le m_s+\frac{\log K}{\lambda}+\frac{\lambda v_s^2}{2}. \]
For $K>1$ and $v_s>0$, choosing $\lambda=\sqrt{2\log K}/v_s$ proves the claim. For $K=1$, the expectation is $m_s$. For $v_s=0$, letting $\lambda\to\infty$ gives the result. The bound does not require independence among $V_1,\ldots,V_K$.\hfill$\square$
\paragraph{Scope.} 
This inequality concerns the expected maximum of random predictions, conditional on a fixed surrogate. It neither bounds oracle rewards nor establishes a confidence interval. The coefficient follows from optimizing the exponential moment upper bound above. We do not claim that it is the smallest valid coefficient for every finite $K$ or every offspring distribution.

The implementation uses the sample mean and sample standard deviation of the surviving predictions in \eqref{eq:sigmag}--\eqref{eq:startscore}. These are not known population parameters: the sub-Gaussian scale $v_s$ can exceed the population standard deviation, and sample estimates have sampling error. Screening and deduplication also affect the offspring distribution. The population assumptions must hold for the variables to which the proposition is applied. GDA does not estimate or certify such a scale. The bound motivates the $\sqrt{2\log K}$ dependence, while the empirical score remains an acquisition rule with multiplier $c$. Its coefficient uses the configured $K$ and its sample statistics use the actual survivor count $n_t(s)$, with zero dispersion for a single survivor.

The empirical acquisition score can also be lower than the highest predicted reward among the sampled offspring. For $K=n=16$, fifteen predictions equal to zero and one prediction equal to one have mean $1/16$ and sample standard deviation $1/4$. At $c=1$, their acquisition score is about $0.651$, below the sampled maximum of one. Dispersion can also reflect low predicted rewards, so a larger bonus alone does not establish a better parent.

\section{Greedy selection and its scope} \label{app:selection}
\paragraph{The selection rule.} 
For a finite reference set $U$, eligible set $E$, scores $v$, and requested size $h\le|E|$, initialize $S_0=\varnothing$ and $d_0(u)=0$. At step $\ell=1,\ldots,h$, choose
\begin{equation}
s_\ell\in\operatorname*{arg\,max}_{s\in E\setminus S_{\ell-1}} \left\{\zeta v(s)+(1-\zeta)\sum_{u\in U} \max\{\sm(u,s)-d_{\ell-1}(u),0\}\right\},
\label{eq:greedy}
\end{equation}
then set $S_\ell=S_{\ell-1}\cup\{s_\ell\}$ and $d_\ell(u)=\max\{d_{\ell-1}(u),\sm(u,s_\ell)\}$. A fixed candidate order resolves ties. Parent selection uses $U=\Mem_{t-1}$, $E=\{s\in U:n_t(s)>0\}$, $v=A_t$, and $h=\min\{B,|E|\}$. Memory selection uses $U=E=\mathcal K_t$, $v=q_t$, and $h=\min\{J,|\mathcal K_t|\}$. If $h=0$, the result is empty.

\paragraph{The classical guarantee.}
With $\sm\in[0,1]$ and $\zeta\in[0,1]$, the coverage marginal in \eqref{eq:greedy} decreases as $S$ grows. The quality term is modular, so $\Phi_U$ is submodular even when some quality scores are negative. If all scores are nonnegative, $\Phi_U$ is also normalized and monotone. Greedy then has the standard cardinality-constrained guarantee \citep{nemhauser1978}:
\[ \Phi_U(S_h;v)\ge \left[1-\left(1-\frac1h\right)^h\right] \max_{S\subseteq E,\,|S|\le h}\Phi_U(S;v) \ge(1-1/e)\max_{S\subseteq E,\,|S|\le h}\Phi_U(S;v),\qquad h\ge1. \]
Indeed, submodularity and monotonicity imply that the best remaining marginal gain is at least $[\Phi_U(S^*;v)-\Phi_U(S_\ell;v)]/h$ for an optimal feasible set $S^*$. Applying this inequality for $h$ greedy steps proves the bound. It is a guarantee for this fixed set objective, not for discovery yield or the adaptive search as a whole.

For signed scores, the implementation still fills the requested size, even if remaining marginal gains are negative. The monotone guarantee above may not apply. Adding a common constant to make every score nonnegative preserves the greedy order and the optimum among sets of size $h$, but changes the objective by a term proportional to $|S|$. A guarantee for that shifted objective is not the same multiplicative guarantee for the original scores. No such guarantee is claimed for signed scores. The implementation uses the summed coverage term. Its balance with quality therefore depends on both reward scale and $|U|$.

\paragraph{Child selection.} \label{app:beta}
The ensemble spread $\sigma_{r,t-1}(x)$ in \eqref{eq:childacq} measures disagreement among model predictions. We use it as an uncertainty proxy for ranking offspring, without assuming that it bounds the prediction error. The choice $\beta_t=\sqrt{2\log\max\{N_t,1\}}$ therefore specifies a ranking rule, not a simultaneous confidence guarantee. The medians for $\gamma_t$ use the concatenated survivor lists of selected parents, retaining repeated entries when an offspring has several proposing parents. When $\operatorname{med}(\nov_t)>\varepsilon_{\mathrm{nov}}$, the median novelty bonus equals $\tilde\gamma\,\operatorname{med}(\sigma_r)$. This scales novelty relative to the unweighted ensemble spread $\sigma_r$, while $\beta_t$ separately weights the ensemble spread term. Duplicate finalists are removed after child selection without adding replacements.

\section{Proposal operators and parent context} \label{app:context}
\paragraph{Graph GA.}
Crossover pairs the focal parent with another memory molecule sampled with weights proportional to $\exp(q_{t-1}(u)/\varsigma)$, followed by mutation \citep{jensen2019ga,tripp2023ga}. The temperature is derived from the spread of partner quality scores, with a positive numerical floor. The parent itself is used if no alternative partner exists. The operator rejects invalid products and duplicates within each parent's proposal list before the shared screening step. Thus even an operator without trainable weights changes its proposal distribution as the memory changes.

\paragraph{Fragment recombination.}
BRICS rules \citep{degen2008brics} decompose the parent and a support set of its labelled direct children. The support set contains at most $r$ children ranked by predicted mean plus an ensemble spread bonus, using the previous round's candidate count to set that bonus. Additional source molecules are sampled from memory when needed. The operator deduplicates and caps the fragment pool, then recombines compatible fragments. Rebuilding can add further memory sources. Products do not need to retain a particular parent scaffold. The same structural, SA and previously queried screens apply. Both operators supply parent-conditioned proposals, but their proposal distributions differ.

\section{Experimental details} \label{app:protocol}
\textbf{\textsc{DOCKSTRING} Objectives.} Let $s(x,t)$ be the AutoDock Vina score of molecule $x$ against target $t$. With QED denoting the quantitative estimate of drug-likeness, the \textsc{dockstring} objectives are
\begin{align}
f_{\mathrm{F2}}(x)&=s(x,\mathrm{F2})+10\,(1-\mathrm{QED}(x)),\\
f_{\mathrm{PPAR}}(x)&=\max_{t\in\{\mathrm{PPARA},\mathrm{PPARD},\mathrm{PPARG}\}}s(x,t)+10\,(1-\mathrm{QED}(x)),\\
f_{\mathrm{JAK2}}(x)&=s(x,\mathrm{JAK2})-\min\{s(x,\mathrm{LCK})+8.1,0\}+10\,(1-\mathrm{QED}(x)).
\end{align}
We maximize $y=-f$ without reward normalization. Lower docking scores indicate stronger predicted binding. The F2 objective favors binding to F2, while the PPAR objective improves the least favorable docking score across the three PPAR receptors. The JAK2 objective favors binding to JAK2 while penalizing strong predicted binding to LCK, specifically when the LCK docking score is below $-8.1$. All three objectives include the same QED-based drug-likeness penalty and follow the DOCKSTRING reference implementation.

\textbf{GEAM Objectives.} For target $t$, let $d_t(x)$ denote the QuickVina2 docking score, $\mathrm{QED}(x)$ the quantitative estimate of drug-likeness, and $\mathrm{SA}(x)$ the synthetic-accessibility score. GEAM maximizes the multiplicative reward \begin{equation} R_t(x)= \operatorname{clip}\!\left(-\frac{d_t(x)}{20};0,1\right) \operatorname{clip}\!\left(\mathrm{QED}(x);0,1\right) \operatorname{clip}\!\left(\frac{10-\mathrm{SA}(x)}{9};0,1\right). \end{equation} Thus, high reward requires favorable docking, high QED, and low SA simultaneously. QuickVina2 scores are used for all GEAM oracle labels. The source docking and property columns are not used as oracle labels.

\textbf{Corpora and partitions.} We retain molecules scored on every required target that pass structural screening: a connected, neutral graph with no radical electrons, elements C, N, O, F, P, S, Cl, Br or I, and at most $64$ heavy atoms. Bond orders are $1$--$3$ after Kekulization. The resulting corpora contain $244{,}544$, $244{,}542$ and $244{,}541$ molecules for F2, JAK2 and PPAR. For each task, we withhold the $2{,}446$ highest reward molecules (top $1\%$). Using the fixed split seed \texttt{20260101}, we randomly assign the remaining molecules to pretraining, initialization, and reference partitions that contain approximately $60\%$, $5\%$, and $34\%$ of the complete filtered corpus, respectively.

The GEAM search corpus uses molecular identities from the official ZINC250k file. Structural filtering and identity deduplication leave $168{,}129$ molecules per target. Using the fixed split seed \texttt{20260101}, the GEAM corpus is divided into hidden ($1{,}682$ molecules), pretraining ($100{,}877$), initialization ($8{,}406$), and reference ($57{,}164$) partitions. The shared $D_0$ contains $512$ molecules sampled without replacement from the initialization partition. The pretraining and initialization partitions define the visible corpus. The hidden partition is reserved for post-hoc evaluation. Source docking and property columns are not used as oracle labels.

\textbf{Budget and replication.} All methods use the same $512$ initial labels within a task and seeds $7,11,13,17,19$. Results use completed batches at $1{,}312$ cumulative evaluations. One charged evaluation returns one molecule's task objective, whether supplied by the corpus table, a cache, or live docking. Failed evaluations also consume budget but do not count as hits. Oracle burden means include only runs that attain the requested hit count, as indicated in the tables.

\textbf{Feasibility settings.} Online proposals pass the shared structural screens and $\mathrm{SA}\le4$. GEAM tasks additionally require $\mathrm{QED}>0.7$ before docking. These task-specific gates apply to all compared methods.

\textbf{Acquisition settings.} GDA uses batch limit $B=8$, rollouts $K=16$, memory size $J=64$, $\zeta=0.7$, $c=1$, $\tilde\gamma=1$ and $\varepsilon_{\mathrm{nov}}=10^{-12}$ on all the tasks. Thus $\kappa=\sqrt{2\log K}\approx2.355$, while $\beta_t=\sqrt{2\log\max\{N_t,1\}}$ changes with the screened candidate count. Novelty scaling follows \eqref{eq:childacq}. It matches the median novelty bonus to the unweighted ensemble spread. GA+screen and Pooled children use $\zeta=1$ for memory selection. The $c=0$ (Figure~\ref{fig:c0}) ablation retains $\zeta=0.7$ and changes only the disagreement multiplier. We sweep $c$ and $\zeta$ in Appendix~\ref{app:sensitivity}. The count-dependent $\beta_t$ and median-based $\gamma_t$ follow the stated formulas. Their definitions do not make the fixed novelty multiplier a tested choice. Rollout count $K$, memory size $J$, batch limit $B$, and $\tilde\gamma$ remain fixed and are not independently swept.

\textbf{Surrogates.}\label{app:surrogate} Each ensemble has five members and is refit after every nonempty round. RF members contain $300$ trees trained on bootstrap samples of $80\%$ of the labelled set, using $2048$-bit Morgan fingerprints with radius $2$. GNN members have four message-passing layers of width $192$ and dropout $0.1$. They use bootstrap training samples, AdamW with learning rate $10^{-3}$ and weight decay $10^{-5}$, batch size $64$, and at most $30$ epochs with validation-based early stopping (patience five). Predictions are returned in the original reward units.

\textbf{Reinforcement-learning baselines.} Our REINVENT and Augmented Memory implementations use three-layer GRU priors with hidden size $512$, pretrained on pretraining partition SMILES for $40$ epochs and selected by validation likelihood. DOCKSTRING uses task-specific priors, while the GEAM tasks share a ZINC250k-derived prior. Both agents are initialized from this prior and adapted to $D_0$ for five epochs before online search. Policy updates use the augmented-likelihood objective with $\sigma=120$, Adam with learning rate $5\times10^{-4}$, and the transformed score $S(x)=\operatorname{clip}((y(x)-4.25)/5.75,0,1)$ on DOCKSTRING. For GEAM, $S(x)=R_t(x)$, which is already in $[0,1]$. Evaluation metrics use the original rewards. Augmented Memory additionally maintains a buffer of the $100$ highest-scoring molecules and performs ten replay updates with randomized SMILES after each oracle batch, without additional oracle evaluations. Our implementation of Saturn uses a $12$-layer Mamba generator pretrained on pretraining-partition SMILES, with model width $256$ and state size $16$. It uses $\sigma=128$, learning rate $10^{-4}$, five initialization-adaptation epochs, a $100$-molecule buffer, ten randomized-SMILES replay updates, and ten experience-replay samples per update. A Bemis--Murcko filter uses a scaffold bucket size of ten. Selective memory purging removes buffer entries with a saturated scaffold before replay. Learning-score transformations follow the benchmark-specific definitions above. For the GEAM and GenMol methods, we use their released implementations through the task oracle interface. GEAM fits its fragment scorer to the initialization labels and constructs its initial fragment vocabulary from those molecules. Its original setup uses ZINC250k to train this scorer and extract fragments \citep{lee2024geam}. The reduced task-specific training set may contribute to its lower yield here. GenMol retains its pretrained generator, builds the initial fragment vocabulary from the initialization molecules, and uses $80$ warmup evaluations within the $800$-evaluation online cap. These comparisons concern the adaptations to our limited-label protocol. The sequential restart control uses screened-GA selection and resets parent memory every $12$ rounds. It retains accumulated labels and the surrogate and excludes previously queried molecules. Reseeding excludes the outgoing memory and current batch and preferentially uses unused initialization molecules. It therefore tests repeated memory restarts within one campaign, without obtaining a new initialization set. Per-seed yields appear in Table~\ref{tab:restart-seeds}. 

\textbf{Evaluation cost.} For \textsc{dockstring}, a live objective evaluation requires one target docking for F2, two for JAK2 and three for PPAR. Corpus lookups and cached scores require no new docking. We used a fixed docking seed throughout. Mean recorded online runtime for the three RF-based selection policies ranges from $4.3$ to $14.3$ hours across tasks. Initialization, pretraining and checkpoint writing are not included in this timing measure. For GEAM, each live objective evaluation requires one docking calculation against the task's target. Failed docking attempts still consume budget.

\section{Evaluation metrics} \label{app:metrics}
Hit yield counts successful online queries with distinct InChIKeys, falling back to canonical SMILES when needed. Hit yield and oracle burden are defined in Section~\ref{sec:method}. We also report the following measures.

\textbf{Best and top-$k$ rewards.} Best-so-far reward is the largest observed reward. Top-$k$ mean reward averages the $k$ largest rewards available at a given point, including $D_0$ and subsequent evaluations. We use $k=10$ and $k=20$. Together, these measure the strongest individual result and the quality of a small candidate set. Each reward curve starts at the value computed from the shared initialization.

\textbf{Structural diversity.} We measure structural diversity among the $100$ highest-reward molecules from successful online queries in each run. IntDiv1 equals one minus the average Tanimoto similarity over all pairs of distinct molecules, using Morgan fingerprints with radius $2$ and counting each pair once. We also report the number of distinct Bemis--Murcko scaffolds in the same set. Results for these metrics are reported in the proposal-operator comparison in Appendix~\ref{app:operator}.

\textbf{Scaffold-level hit yield.} We count distinct Bemis--Murcko scaffolds among all successful, distinct online top-$1\%$ hits in a run (Table~\ref{tab:scaffold-yield}). This reward-threshold set differs from the fixed-size top-$100$ set used in the proposal-operator comparison. Appendix~\ref{app:structural-detail} reports per-seed scaffold counts and the evaluated subsets for its internal-diversity comparisons.

\textbf{Synthetic accessibility.} We report the mean fragment-based SA score \citep{ertl2009sa} over the same top $100$ queries in the proposal-operator comparison (Appendix~\ref{app:operator}). Lower SA scores indicate lower estimated synthesis difficulty. Appendix~\ref{app:sa} investigates how stricter SA cutoffs affect discovery performance and the median SA score of successful online queries.

\section{Per-task results} \label{app:per-task}
\begin{figure}[htbp]
\centering
\includegraphics[width=\textwidth]{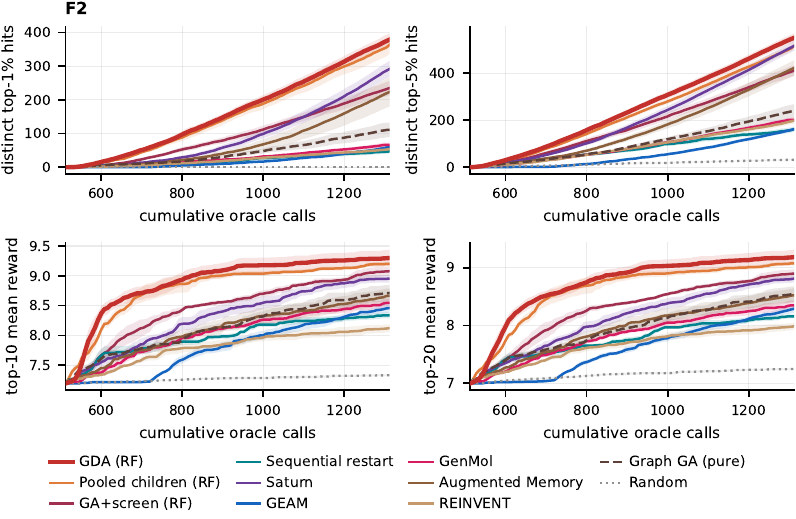}
\caption{F2 \textsc{DOCKSTRING}: hit yield and top-$k$ mean reward. Shading shows standard errors over five seeds.}
\label{fig:app-f2}
\end{figure}

\begin{figure}[htbp]
\centering
\includegraphics[width=\textwidth]{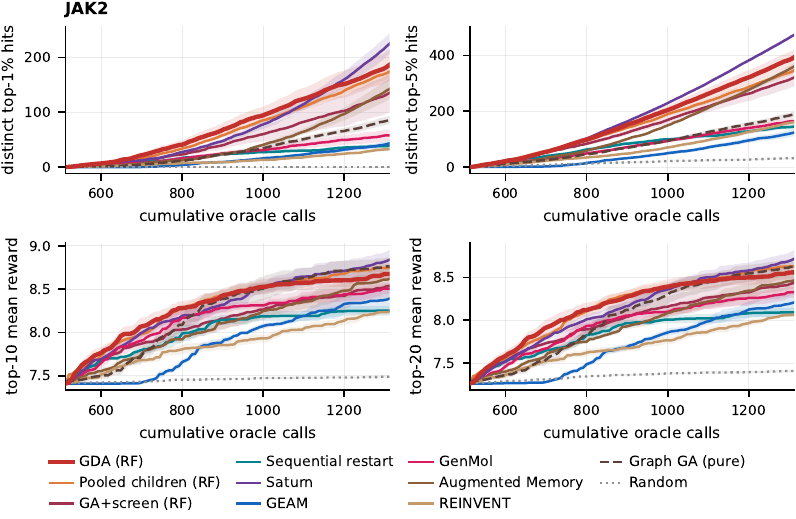}
\caption{JAK2 \textsc{DOCKSTRING}: hit yield and top-$k$ mean reward. Shading shows standard errors over five seeds.}
\label{fig:app-jak2}
\end{figure}

\begin{figure}[htbp]
\centering
\includegraphics[width=\textwidth]{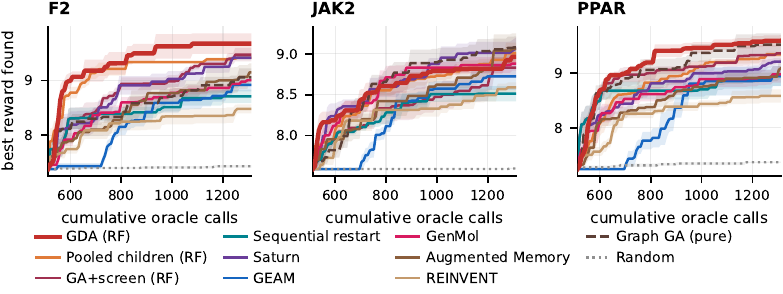}
\caption{Best-so-far reward on all three \textsc{DOCKSTRING} tasks, with standard errors over five seeds.}
\label{fig:app-best}
\end{figure}

\begin{figure}[htbp]
\centering
\includegraphics[width=\textwidth]{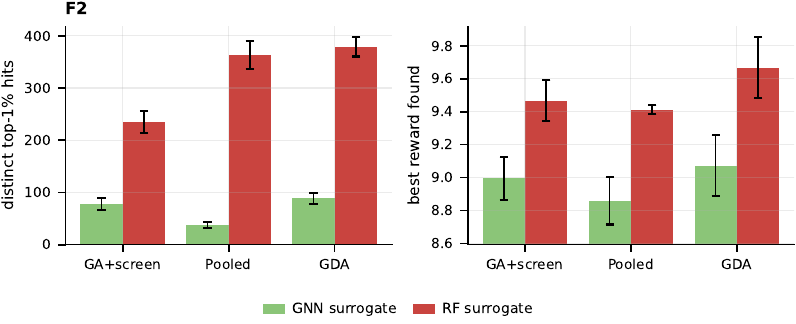}
\caption{F2: acquisition rules with two surrogate families. The best reward axis is truncated.}
\label{fig:app-surr-f2}
\end{figure}

\begin{figure}[htbp]
\centering
\includegraphics[width=\textwidth]{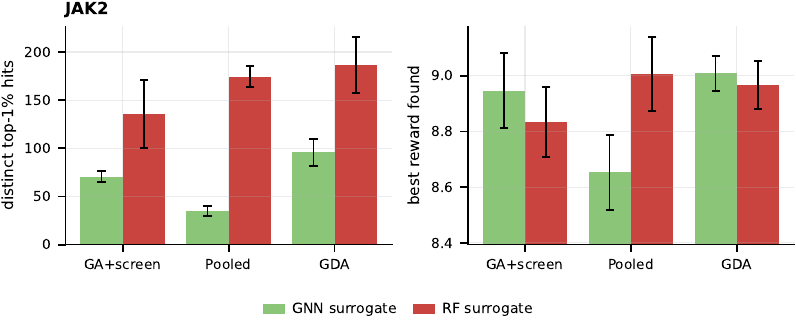}
\caption{JAK2: acquisition rules with two surrogate families. The best reward axis is truncated.}
\label{fig:app-surr-jak2}
\end{figure}

Figures~\ref{fig:app-f2} and~\ref{fig:app-jak2} report hit yield and top-$k$ reward for F2 and JAK2. Among the compared methods, GDA has the highest mean final top-$1\%$ yield on F2, while Saturn has the higher mean on JAK2. Reward-based rankings can differ from hit-yield rankings. The surrogate comparisons in Figures~\ref{fig:app-surr-f2} and~\ref{fig:app-surr-jak2} show higher mean hit yield for RF than GNN ensembles and gains for GDA over pooled selection with either surrogate. Figure~\ref{fig:app-best} reports best-so-far reward, which complements the hit counts and top-$k$ averages. 

\begin{figure*}[t]
\centering
\includegraphics[width=\textwidth]{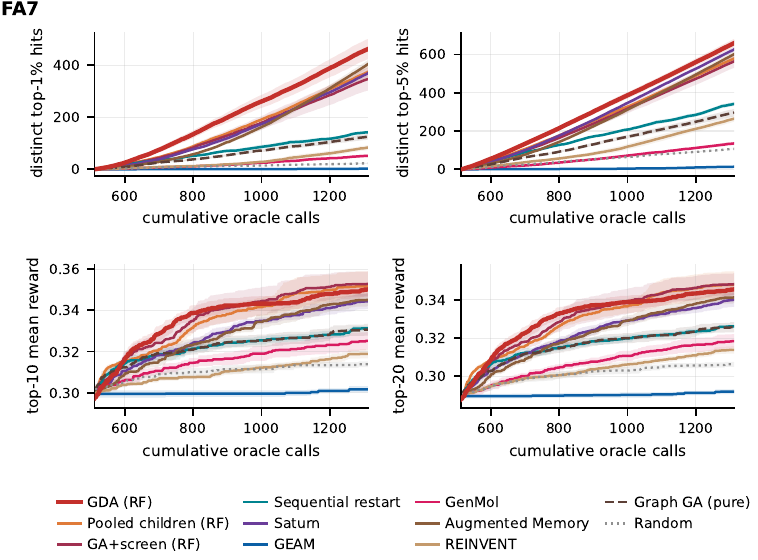}
\caption{FA7: top-$1\%$ and top-$5\%$ hit yields (top row) and running top-$10$ and top-$20$ mean GEAM rewards (bottom row). Oracle call and molecule counting conventions follow Figure~\ref{fig:ppar-main}. Shading shows standard errors across five seeds.}
\label{fig:geam-fa7-main}
\end{figure*}

\begin{figure*}[t]
\centering
\includegraphics[width=\textwidth]{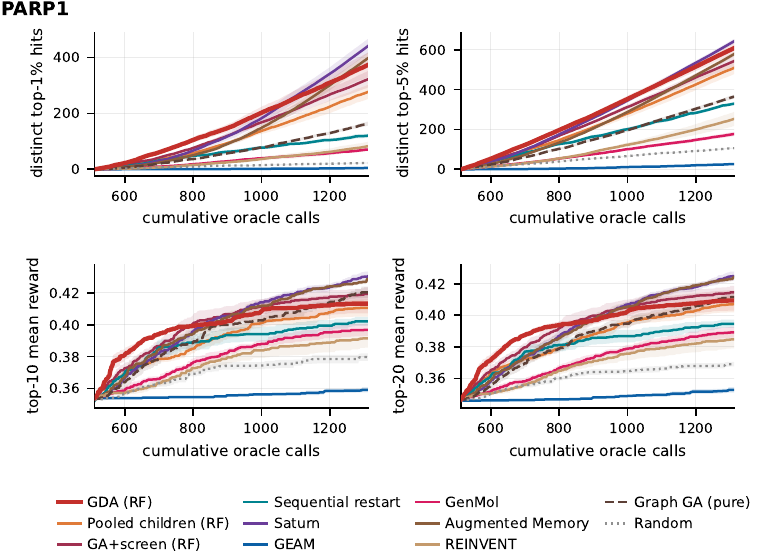}
\caption{PARP1 GEAM: hit yield and top-$k$ mean reward. Shading shows standard errors over five seeds.}
\label{fig:app-geam-parp1}
\end{figure*}

\begin{figure*}[t]
\centering
\includegraphics[width=\textwidth]{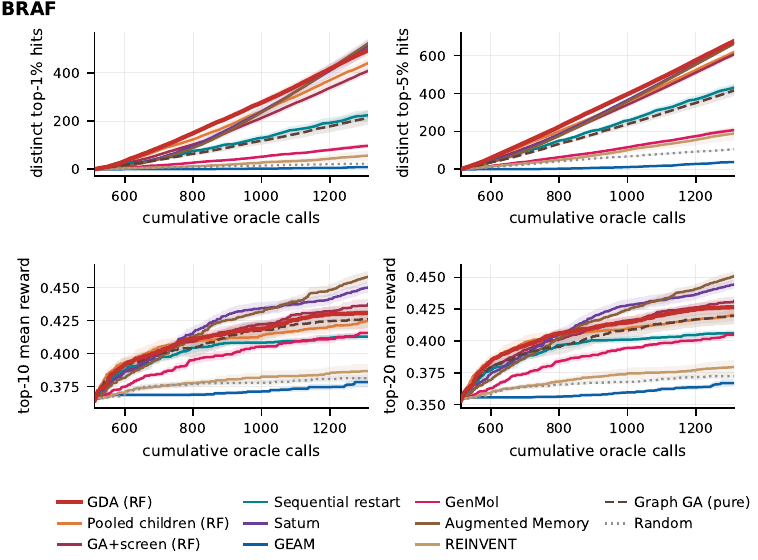}
\caption{BRAF GEAM: hit yield and top-$k$ mean reward. Shading shows standard errors over five seeds.}
\label{fig:app-geam-braf}
\end{figure*}

For GEAM, Figures~\ref{fig:geam-fa7-main}, \ref{fig:app-geam-parp1}, and~\ref{fig:app-geam-braf} show hit yields and running top-$10$ and top-$20$ mean rewards for FA7, PARP1, and BRAF. Table~\ref{tab:geam-yield-top5} reports final top-$5\%$ yields.

\paragraph{Budget profiles.}\label{app:budget-profiles} We examine the last completed batch within $200$, $400$, $600$, and $800$ online evaluations in the recorded runs, with initialization fixed at $512$. These checkpoints correspond to cumulative caps of $712$, $912$, $1{,}112$, and $1{,}312$. Curves are shown in Figure~\ref{fig:ppar-main} and the per-task figures in this appendix. At $200$ online calls, GDA yields $55.6$, $23.6$, and $58.0$ hits on F2, JAK2, and PPAR, versus Saturn's $14.6$, $13.4$, and $23.2$. On FA7, BRAF, and PARP1, the respective means are $79.0$, $94.4$, and $64.4$ for GDA versus $42.8$, $51.8$, and $34.2$ for Saturn. Saturn later achieves higher final yield on JAK2, BRAF, and PARP1. These profiles measure progress within the recorded searches. They do not vary initialization size or retune the methods for each budget.

\begin{table}[t]
\centering
\small
\setlength{\tabcolsep}{4pt}
\caption{Final distinct GEAM top-$5\%$ hit yields after 800 online
oracle calls. Values are mean $\pm$ standard error over five paired seeds.}
\label{tab:geam-yield-top5}
\begin{tabular}{lccc}
\toprule
Method & PARP1 & BRAF & FA7 \\
\midrule
\textbf{GDA (RF) (ours)}
& $608.2\pm25.9$ & $676.4\pm11.9$ & $659.0\pm21.9$ \\
GA+screen (RF)
& $543.2\pm26.7$ & $606.6\pm16.0$ & $563.4\pm33.8$ \\
Pooled (RF)
& $509.2\pm31.6$ & $618.6\pm15.4$ & $578.2\pm15.9$ \\
Sequential restart
& $329.4\pm7.6$ & $430.8\pm19.6$ & $341.4\pm10.4$ \\
Graph GA
& $365.0\pm10.1$ & $416.0\pm28.7$ & $296.0\pm19.0$ \\
REINVENT
& $253.0\pm35.2$ & $189.6\pm36.4$ & $264.2\pm15.6$ \\
Augmented Memory
& $578.2\pm11.1$ & $662.8\pm7.2$ & $601.2\pm15.1$ \\
Saturn
& $642.6\pm12.0$ & $665.8\pm11.6$ & $625.6\pm12.1$ \\
GenMol
& $177.0\pm10.6$ & $207.0\pm10.3$ & $135.0\pm8.7$ \\
GEAM
& $26.2\pm3.0$ & $38.4\pm3.7$ & $13.4\pm2.4$ \\
Random
& $105.8\pm3.1$ & $105.8\pm4.7$ & $106.6\pm1.3$ \\
\bottomrule
\end{tabular}
\end{table}

\section{Controlled parent-score comparisons}
\label{app:parent-diagnostics}

The maximum and top-$4$ rules change only the parent score, retaining generation, screening, coverage, child selection, and the memory-update rule. Figure~\ref{fig:c0} shows their yield trajectories. Table~\ref{tab:paired-parent-scores} reports paired endpoint differences using the same five seeds, rather than subtracting independently estimated standard errors.

\begin{table}[htbp]
\centering\small
\setlength{\tabcolsep}{3pt}
\caption{Paired differences in final top-$1\%$ hit yield, GDA minus
each control, as mean $\pm$ standard error. The adjacent $+$ column
counts seeds favoring GDA.}
\label{tab:paired-parent-scores}
\begin{tabular}{lrrrrrr}
\toprule
Task & GDA minus $c=0$ & $+$ & GDA minus max & $+$ & GDA minus top-$4$ & $+$ \\
\midrule
F2 & $+127.8\pm31.7$ & 5/5 & $+75.4\pm68.3$ & 4/5 & $+62.6\pm34.0$ & 4/5 \\
JAK2 & $+22.4\pm37.6$ & 3/5 & $-17.6\pm50.6$ & 2/5 & $+3.4\pm51.9$ & 2/5 \\
PPAR & $+119.6\pm40.3$ & 5/5 & $+27.0\pm42.8$ & 3/5 & $+78.4\pm24.4$ & 5/5 \\
FA7 & $+106.0\pm34.5$ & 5/5 & $+61.0\pm32.7$ & 4/5 & $+24.6\pm36.6$ & 3/5 \\
BRAF & $+0.2\pm24.3$ & 2/5 & $-34.6\pm45.4$ & 2/5 & $-5.8\pm51.5$ & 2/5 \\
PARP1 & $+2.6\pm66.9$ & 3/5 & $-9.6\pm60.4$ & 2/5 & $-50.2\pm74.2$ & 3/5 \\
\bottomrule
\end{tabular}
\end{table}

\paragraph{Position of the selected child.}
For a queried child $x$ proposed by parent $s$, define $z=[\mu_{t-1}(x)-\bar\mu_{t-1}(s)]/\sigma_{g,t-1}(s)$ when $\sigma_{g,t-1}(s)>0$. We examine successful, distinct online queries within the evaluation cap and average within each run before averaging over seeds. The fraction with $z>0$ is $98.4\%$ on F2, $91.3\%$ on JAK2, and $97.6\%$ on PPAR. Mean $z$ is $1.45$, $1.35$, and $1.36$, respectively. Thus child selection generally chooses the upper part of the sampled predictions. Ensemble spread and novelty can lead it to choose a child other than the one with the largest predicted mean. These observations do not establish that higher parent dispersion guarantees a better oracle-reward distribution.

\section{Sensitivity to acquisition settings}
\label{app:sensitivity}
We vary the disagreement multiplier $c$ on F2 and JAK2 and the shared quality--coverage weight $\zeta$ on F2, retaining the other settings. Tables~\ref{tab:sensitivity-c} and~\ref{tab:sensitivity-zeta} report distinct top-$1\%$ hits over five seeds. The submitted defaults are unchanged.

\begin{table}[htbp]
\centering\small
\caption{Disagreement-weight sensitivity, mean $\pm$ standard error. The default is $c=1$.}
\label{tab:sensitivity-c}
\begin{tabular}{lrrrr}
\toprule
Task & $c=0$ & $c=0.5$ & $c=1$ & $c=2$ \\
\midrule
F2 & $251.2\pm31.9$ & $320.8\pm40.9$ & $379.0\pm18.6$ & $374.8\pm36.3$ \\
JAK2 & $164.2\pm10.5$ & $215.6\pm26.0$ & $186.6\pm28.9$ & $214.0\pm34.5$ \\
\bottomrule
\end{tabular}
\end{table}

\begin{table}[htbp]
\centering\small
\caption{F2 coverage-weight sensitivity, mean $\pm$ standard error. The same $\zeta$ changes parent selection and memory coverage together. The default is $\zeta=0.7$.}
\label{tab:sensitivity-zeta}
\begin{tabular}{lrrr}
\toprule
Setting & $\zeta=0.5$ & $\zeta=0.7$ & $\zeta=1$ \\
\midrule
Top-$1\%$ hits & $304.6\pm26.1$ & $379.0\pm18.6$ & $369.0\pm34.5$ \\
\bottomrule
\end{tabular}
\end{table}

Every tested positive $c$ gives a higher mean yield than $c=0$ on both tasks. F2 has similar means at $c=1$ and $c=2$, whereas JAK2 has its highest observed mean at $c=0.5$. Setting $\zeta=1$ removes coverage from both selection and memory, giving $369.0\pm34.5$ F2 hits versus $379.0\pm18.6$ at the default. This does not isolate memory coverage alone.

The $c$ sweep changes the strength of the $\sqrt{2\log K}$ bonus at a fixed rollout count. It does not test changing the number or composition of sampled offspring. The child coefficient $\beta_t$ is computed from the surviving candidate count, and $\gamma_t$ rescales novelty using the current medians. The default $\tilde\gamma=1$ matches novelty to unweighted ensemble spread, while $\beta_t$ separately weights that spread. These are prescribed ranking and scale conventions, not calibrated confidence guarantees. We do not independently vary $K$, $J$, $B$, or $\tilde\gamma$. The $\zeta$ sweep does not test memory capacity. The SA-cutoff comparison is shown in Appendix~\ref{app:sa}, including its increased proposal allowances at stricter cutoffs.

\section{Structural breadth and per-seed results}
\label{app:structural-detail}
Table~\ref{tab:scaffold-seeds} gives the per-seed scaffold counts underlying Table~\ref{tab:scaffold-yield}. Table~\ref{tab:intdiv-baselines} reports complementary internal-diversity comparisons, with the evaluated subsets stated explicitly. These results distinguish molecule-level yield from structural breadth. Table~\ref{tab:restart-seeds} supplies the individual restart outcomes underlying the mean curves.

\begin{table}[htbp]
\centering\small
\caption{Distinct Bemis--Murcko scaffolds among top-$1\%$ hits in each seed, underlying the main-paper scaffold table.}
\label{tab:scaffold-seeds}
\begin{tabular}{llrrrrr}
\toprule
Task & Method & 7 & 11 & 13 & 17 & 19 \\
\midrule
F2 & GDA & 402 & 79 & 49 & 167 & 160 \\
F2 & Saturn & 167 & 178 & 192 & 175 & 165 \\
F2 & Augmented Memory & 224 & 123 & 142 & 107 & 151 \\
JAK2 & GDA & 20 & 61 & 35 & 73 & 81 \\
JAK2 & Saturn & 90 & 98 & 131 & 109 & 126 \\
JAK2 & Augmented Memory & 95 & 80 & 78 & 76 & 60 \\
PPAR & GDA & 290 & 157 & 372 & 158 & 311 \\
PPAR & Saturn & 185 & 145 & 224 & 164 & 257 \\
PPAR & Augmented Memory & 167 & 184 & 191 & 297 & 83 \\
FA7 & GDA & 8 & 504 & 374 & 486 & 33 \\
FA7 & Saturn & 190 & 140 & 142 & 134 & 114 \\
FA7 & Augmented Memory & 60 & 110 & 90 & 90 & 117 \\
BRAF & GDA & 57 & 93 & 201 & 81 & 149 \\
BRAF & Saturn & 216 & 241 & 217 & 279 & 222 \\
BRAF & Augmented Memory & 182 & 155 & 209 & 166 & 197 \\
PARP1 & GDA & 68 & 85 & 186 & 57 & 190 \\
PARP1 & Saturn & 211 & 173 & 172 & 236 & 192 \\
PARP1 & Augmented Memory & 261 & 192 & 147 & 176 & 229 \\
\bottomrule
\end{tabular}
\end{table}

\begin{table}[htbp]
\centering\small
\caption{Internal diversity (IntDiv1), mean $\pm$ standard error. DOCKSTRING uses the top $100$ successful online queries by reward. GEAM uses all distinct online top-$1\%$ hits. Subsets differ between benchmarks, so comparisons are within each task.}
\label{tab:intdiv-baselines}
\begin{tabular}{lrrr}
\toprule
Task & GDA & Saturn & Augmented Memory \\
\midrule
F2 & $0.536\pm0.027$ & $0.686\pm0.024$ & $0.711\pm0.037$ \\
JAK2 & $0.558\pm0.028$ & $0.732\pm0.021$ & $0.737\pm0.025$ \\
PPAR & $0.491\pm0.014$ & $0.730\pm0.020$ & $0.648\pm0.040$ \\
FA7 & $0.554\pm0.025$ & $0.776\pm0.003$ & $0.731\pm0.007$ \\
BRAF & $0.574\pm0.011$ & $0.730\pm0.010$ & $0.717\pm0.008$ \\
PARP1 & $0.497\pm0.017$ & $0.755\pm0.008$ & $0.718\pm0.014$ \\
\bottomrule
\end{tabular}
\end{table}

\begin{table}[htbp]
\centering\small
\caption{Sequential-restart top-$1\%$ hit yield by seed. The reset policy is specified in Appendix~\ref{app:protocol}.}
\label{tab:restart-seeds}
\begin{tabular}{lrrrrr}
\toprule
Task & 7 & 11 & 13 & 17 & 19 \\
\midrule
F2 & 33 & 49 & 55 & 34 & 64 \\
JAK2 & 37 & 24 & 51 & 45 & 36 \\
PPAR & 98 & 63 & 71 & 64 & 83 \\
FA7 & 142 & 164 & 138 & 135 & 132 \\
BRAF & 192 & 230 & 269 & 159 & 273 \\
PARP1 & 109 & 124 & 106 & 116 & 147 \\
\bottomrule
\end{tabular}
\end{table}

GDA has higher mean hit yield than this restart control on all six tasks. The comparison tests the specified $12$-round reset schedule and does not establish that every restart strategy is inferior.

\section{Oracle burden at the top-1\% threshold} \label{app:ob1}
\begin{table}[t]
\centering\small
\setlength{\tabcolsep}{3.5pt}
\caption{Cumulative oracle calls to reach $10$, $50$ and $100$ distinct top-$1\%$ hits (lower is better) for \textsc{DOCKSTRING}. Means include only seeds that reach the requested count. Superscripts show the number of successful seeds when fewer than five do. A dash indicates no successful seeds. Random is omitted because it reaches none of these counts on any task within the budget. Bold identifies GDA, not column minima.}
\label{tab:ob}
\begin{tabular}{lccccccccc}
\toprule
& \multicolumn{3}{c}{F2} & \multicolumn{3}{c}{JAK2} & \multicolumn{3}{c}{PPAR} \\
\cmidrule(lr){2-4}\cmidrule(lr){5-7}\cmidrule(lr){8-10}
Method & @10 & @50 & @100 & @10 & @50 & @100 & @10 & @50 & @100 \\
\midrule
\textbf{\alg{} (ours)} & \textbf{582} & \textbf{705} & \textbf{810} & \textbf{634} & \textbf{854} & \textbf{1050} & \textbf{590} & \textbf{699} & \textbf{807} \\
Pooled children & 589 & 722 & 826 & 632 & 871 & 1063 & 645 & 822 & 991 \\
GA+screen & 647 & 802 & 973 & 662 & 993 & 1173$^{3}$ & 582 & 716 & 857 \\
Sequential restart & 759 & 1105$^{2}$ & -- & 728 & 1308$^{1}$ & -- & 582 & 1028 & -- \\
Saturn & 686 & 886 & 1014 & 680 & 914 & 1072 & 642 & 822 & 942 \\
GEAM & 891 & 1252$^{4}$ & -- & 907 & 1284$^{2}$ & -- & 939 & 1203$^{3}$ & -- \\
GenMol & 731 & 1152$^{4}$ & -- & 752 & 1192$^{3}$ & -- & 650 & 1032 & 1256$^{2}$ \\
Augmented Memory & 720 & 963 & 1118 & 742 & 1051 & 1194$^{4}$ & 688 & 870 & 987 \\
REINVENT & 786 & 1112$^{2}$ & -- & 899 & -- & -- & 830 & 1166$^{4}$ & 1280$^{1}$ \\
Graph GA & 674 & 1030 & 1172$^{2}$ & 787 & 1109 & 1304$^{2}$ & 630 & 853 & 1054 \\
\bottomrule
\end{tabular}
\end{table}

\begin{table}[t]
\centering
\small
\setlength{\tabcolsep}{3.5pt}
\caption{Cumulative oracle calls required to reach $10$, $50$, and
$100$ distinct top-$1\%$ hits for GEAM. Lower is better. Means are computed over
seeds that reach the requested count. Superscripts show the number of successful seeds when fewer than five do. A dash means no seed reaches the count within the budget. Counts include initialization and are measured at batch completion. Bold identifies GDA.}
\label{tab:geam-ob1}
\begin{tabular}{lccccccccc}
\toprule
& \multicolumn{3}{c}{FA7}
& \multicolumn{3}{c}{BRAF}
& \multicolumn{3}{c}{PARP1} \\
\cmidrule(lr){2-4}\cmidrule(lr){5-7}\cmidrule(lr){8-10}
Method & @10 & @50 & @100 & @10 & @50 & @100 & @10 & @50 & @100 \\
\midrule
\textbf{\alg{} (ours)}
& \textbf{559} & \textbf{665} & \textbf{751}
& \textbf{548} & \textbf{632} & \textbf{721}
& \textbf{561} & \textbf{680} & \textbf{806} \\
Pooled children
& 549 & 708 & 824
& 546 & 647 & 754
& 583 & 770 & 925 \\
GA+screen
& 584 & 725 & 853
& 561 & 679 & 802
& 579 & 724 & 863 \\
Sequential restart
& 581 & 791 & 1069
& 568 & 732 & 909
& 590 & 828 & 1179 \\
Saturn
& 586 & 731 & 861
& 582 & 714 & 814
& 606 & 771 & 875 \\
Augmented Memory
& 602 & 781 & 902
& 595 & 726 & 824
& 618 & 805 & 928 \\
REINVENT
& 770 & 1146 & $1272^{1}$
& 806 & $968^{1}$ & $1192^{1}$
& 755 & $1086^{4}$ & $1228^{2}$ \\
Graph GA
& 606 & 880 & 1182
& 576 & 768 & 960
& 637 & 872 & 1090 \\
GEAM
& -- & -- & --
& $1248^{1}$ & -- & --
& $1296^{1}$ & -- & -- \\
GenMol
& 774 & $1188^{2}$ & --
& 637 & 1002 & $1240^{3}$
& 704 & 1125 & -- \\
Random
& 797 & -- & --
& 788 & -- & --
& 837 & -- & -- \\
\bottomrule
\end{tabular}
\end{table}

Tables~\ref{tab:ob} and~\ref{tab:geam-ob1} extend the main-paper OB@100 comparison to $10$ and $50$ hits. GDA reaches $100$ hits in every seed on all six tasks and has lower mean burden than each external baseline that reaches this count. Success counts are reported because means over successful seeds alone can conceal failures. Random's zero top-$1\%$ yield on \textsc{DOCKSTRING} follows from sampling only the visible pretraining partition.

\section{Oracle burden at the top-5\% threshold} \label{app:ob}

Table~\ref{tab:ob5} reports \textsc{DOCKSTRING} oracle burdens at the top-$5\%$ threshold. Every non-random method reaches all three counts in all five seeds except the GEAM method at $100$ hits on JAK2, which succeeds in four. Random reaches $10$ hits but never $50$ or $100$. Among the methods shown, GDA has the lowest mean burden for $100$ hits on F2 and PPAR. On JAK2, Saturn requires $798$ calls versus $806$ for GDA and Pooled children after rounding. Rankings also vary at smaller requested hit counts.

\begin{table}[htbp]
\centering\small
\setlength{\tabcolsep}{3.5pt}
\caption{Cumulative oracle calls to reach $10$, $50$ and $100$ distinct top-$5\%$ hits on \textsc{DOCKSTRING} where lower is better. Means include only seeds that reach the requested count. A superscript gives the number of successful seeds when fewer than five do. A dash means no seed reaches that count within the $1{,}312$-call budget. Bold identifies GDA, not column minima.}
\label{tab:ob5}
\begin{tabular}{lccccccccc}
\toprule
& \multicolumn{3}{c}{F2} & \multicolumn{3}{c}{JAK2} & \multicolumn{3}{c}{PPAR} \\
\cmidrule(lr){2-4}\cmidrule(lr){5-7}\cmidrule(lr){8-10}
Method & @10 & @50 & @100 & @10 & @50 & @100 & @10 & @50 & @100 \\
\midrule
\textbf{\alg{} (ours)} & \textbf{560} & \textbf{644} & \textbf{721} & \textbf{563} & \textbf{697} & \textbf{806} & \textbf{558} & \textbf{636} & \textbf{718} \\
Pooled children & 554 & 655 & 739 & 556 & 681 & 806 & 555 & 684 & 820 \\
GA+screen & 571 & 689 & 788 & 557 & 691 & 852 & 550 & 648 & 734 \\
Sequential restart & 571 & 777 & 1022 & 557 & 759 & 1027 & 550 & 701 & 917 \\
Saturn & 574 & 696 & 803 & 568 & 693 & 798 & 558 & 670 & 765 \\
GEAM & 774 & 986 & 1150 & 773 & 1005 & 1198$^{4}$ & 795 & 1013 & 1190 \\
GenMol & 606 & 792 & 986 & 598 & 808 & 1037 & 566 & 734 & 938 \\
Augmented Memory & 582 & 750 & 869 & 590 & 774 & 901 & 598 & 742 & 834 \\
REINVENT & 595 & 787 & 992 & 616 & 910 & 1125 & 611 & 797 & 974 \\
Graph GA & 576 & 786 & 955 & 589 & 829 & 1019 & 566 & 702 & 843 \\
Random & 771 & -- & -- & 754 & -- & -- & 734 & -- & -- \\
\bottomrule
\end{tabular}
\end{table}

\section{Wall-clock cost} \label{app:wallclock}
\begin{figure}[htbp]
\centering
\includegraphics[width=\textwidth]{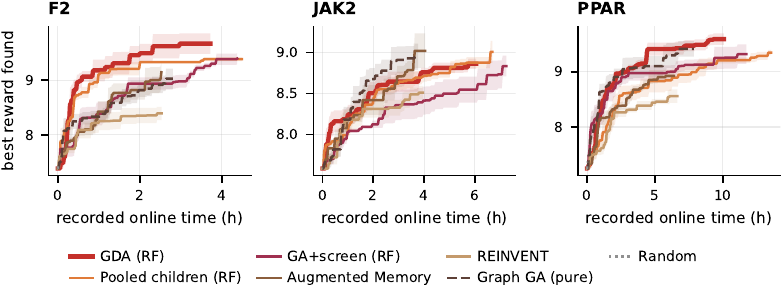}
\caption{Best reward against recorded online time. Each method's curve ends at the shortest recorded duration among its five seeds. Shading shows standard errors.}
\label{fig:app-wallclock}
\end{figure}
Figure~\ref{fig:app-wallclock} compares the best reward found against recorded online runtime. For the RF-based selection policies, the oracle stage accounts for approximately $78$--$93\%$ of mean per-run time fractions across tasks. Runtime coefficients of variation across seeds range from approximately $5$ to $11\%$ for these policies. On JAK2, GDA averages $6.6$ hours, compared with $7.2$ for Pooled children and $7.7$ for GA+screen, while achieving higher mean hit yield. These measurements include generation, selection and model updates, but exclude setup and checkpoint writing. They describe the recorded runs on shared hardware. The experiments were conducted on a Slurm cluster of NVIDIA A100-SXM4 (80 GB) nodes, with each run allocated 8 CPU cores, 80 GB of memory and at most one GPU.

\section{Proposal operator ablation} \label{app:operator}
\begin{figure}[htbp]
\centering
\includegraphics[width=\textwidth]{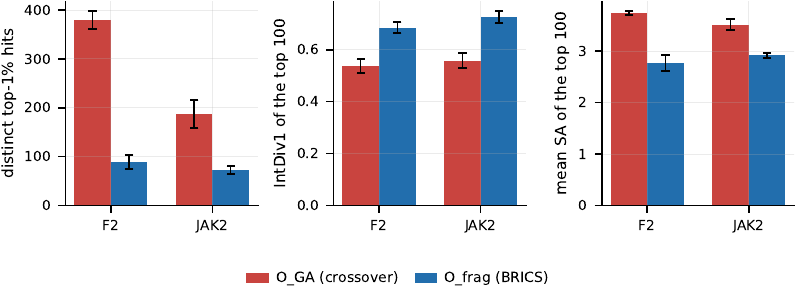}
\caption{Graph GA and BRICS fragment recombination with the same GDA acquisition rule. Bars show means over five seeds. Error bars show standard errors of the means.}
\label{fig:app-operator}
\end{figure}

Figure~\ref{fig:app-operator} compares Graph GA with BRICS fragment recombination under the same GDA acquisition rule. Table~\ref{tab:app-operator-differences} summarizes the changes between operators, pairing runs with the same seed.

\begin{table}[htbp]
\centering
\caption{Changes from Graph GA to BRICS fragment recombination under GDA. Entries are mean paired differences (BRICS minus Graph GA) $\pm$ the standard error of the mean over five seeds. The top $100$ are the highest-reward successful online queries in each run.}
\label{tab:app-operator-differences}
\small
\begin{tabular}{lcc}
\toprule
Metric & F2 & JAK2 \\
\midrule
Distinct top-$1\%$ hits & $-289.8\pm26.0$ & $-114.4\pm25.5$ \\
IntDiv1 of the top $100$ & $+0.148\pm0.026$ & $+0.167\pm0.036$ \\
Scaffolds in the top $100$ & $+37.2\pm15.5$ & $+30.8\pm6.8$ \\
Mean SA of the top $100$ & $-0.97\pm0.19$ & $-0.59\pm0.07$ \\
\bottomrule
\end{tabular}
\end{table}

BRICS recombination yields fewer top-$1\%$ hits on both tasks, but its top-$100$ set has higher internal diversity, more distinct scaffolds, and a lower mean SA score (Table~\ref{tab:app-operator-differences}). These results show that the proposal operator affects the trade-off between hit yield, structural diversity, and estimated synthetic accessibility, even when the GDA acquisition rule is unchanged.

\section{Feasibility filtering} \label{app:sa}
The SA gate rejects proposals before oracle evaluation. Table~\ref{tab:app-sa-cutoffs} reports the F2 results as the cutoff is tightened from $4.0$ to $3.5$ and $3.0$.

\begin{table}[htbp]
\centering
\caption{SA cutoff comparison for GDA on F2. Hit yields and best rewards are means $\pm$ standard errors over five seeds. Oracle burdens are mean cumulative calls to $100$ top-$1\%$ hits, including the $512$ initialization calls. SA medians pool successful online queries across all five seeds.}
\label{tab:app-sa-cutoffs}
\small
\begin{tabular}{lccc}
\toprule
$\tau_{\mathrm{SA}}$ & $4.0$ & $3.5$ & $3.0$ \\
\midrule
Distinct top-$1\%$ hits & $379.0\pm18.6$ & $278.2\pm44.1$ & $185.8\pm15.9$ \\
Best reward & $9.67\pm0.19$ & $9.33\pm0.12$ & $8.92\pm0.10$ \\
Mean calls to $100$ hits & $810$ & $921$ & $1013$ \\
Median SA of online queries & $3.76$ & $3.26$ & $2.71$ \\
\bottomrule
\end{tabular}
\end{table}

All five seeds reach $100$ top-$1\%$ hits at each cutoff. Stricter filtering lowers the median SA score while reducing yield and increasing oracle burden. To compensate for screening losses, the configurations with $\tau_{\mathrm{SA}}=3.5$ and $3.0$ request $6K$ and $15K$ valid proposals per parent, respectively. After screening, we retain at most $K$ survivors for surrogate scoring. The actual survivor count may be smaller: we set $\sigma_g=0$ for a single survivor and exclude parents with none. Thus, this comparison changes both the SA cutoff and the proposal-generation allowance while keeping the oracle budget fixed.

\section{Structures of the discovered molecules} \label{app:structures}
\begin{figure}[htbp]
\centering
\includegraphics[width=\textwidth]{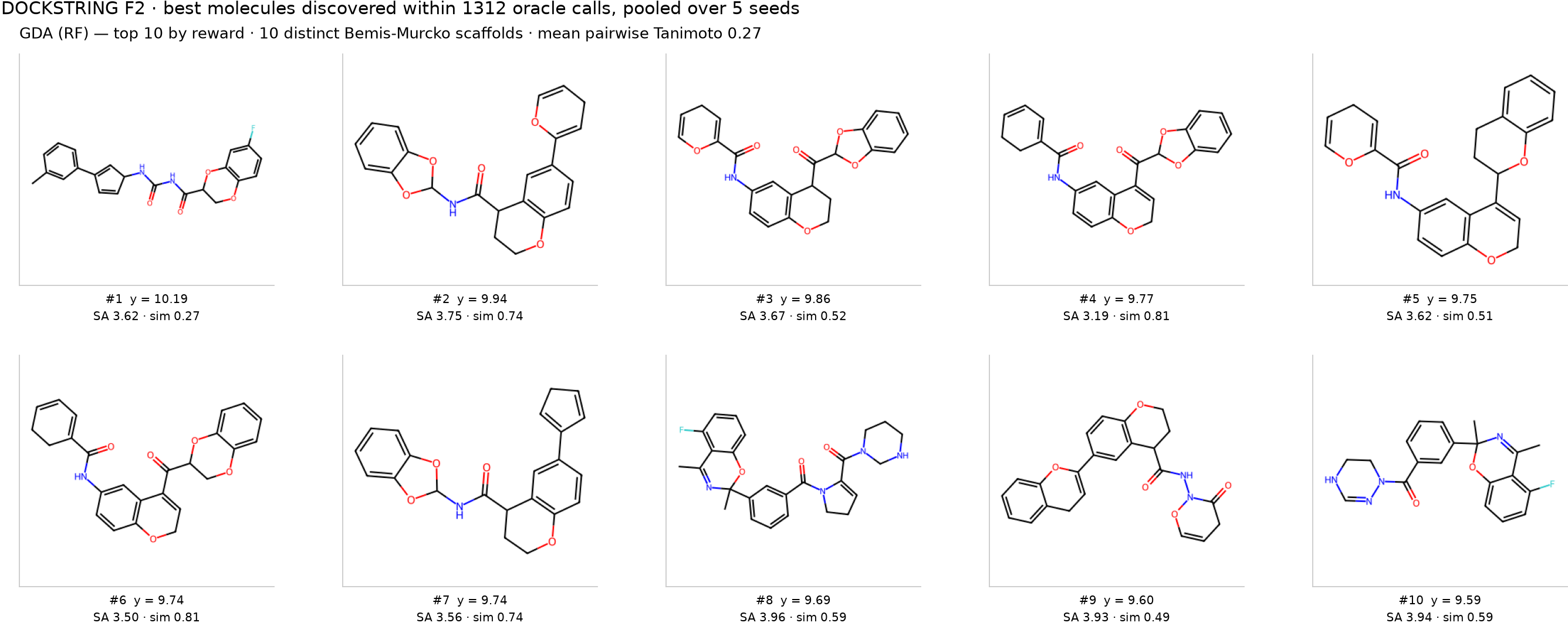}
\caption{F2: the ten highest reward distinct molecules found by GDA.}
\label{fig:struct-f2}
\end{figure}

\begin{figure}[htbp]
\centering
\includegraphics[width=\textwidth]{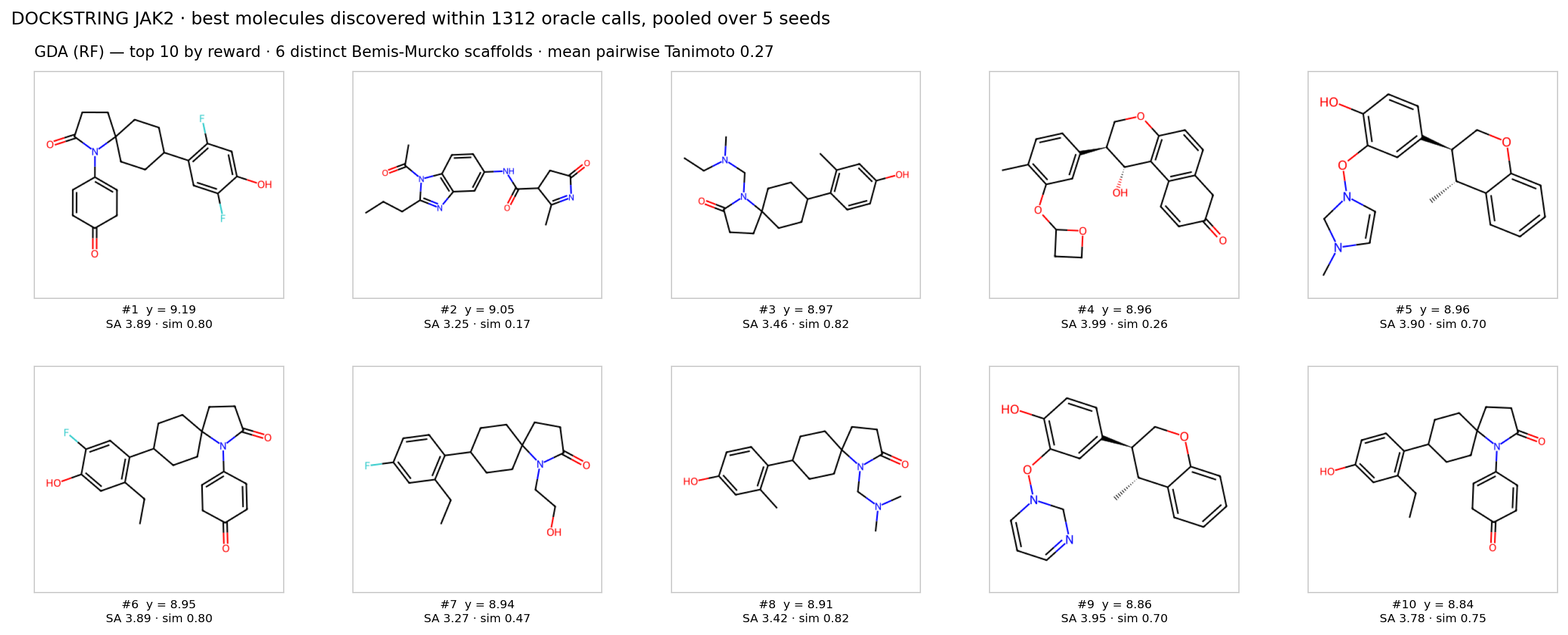}
\caption{JAK2: the ten highest reward distinct molecules found by GDA.}
\label{fig:struct-jak2}
\end{figure}

\begin{figure}[htbp]
\centering
\includegraphics[width=\textwidth]{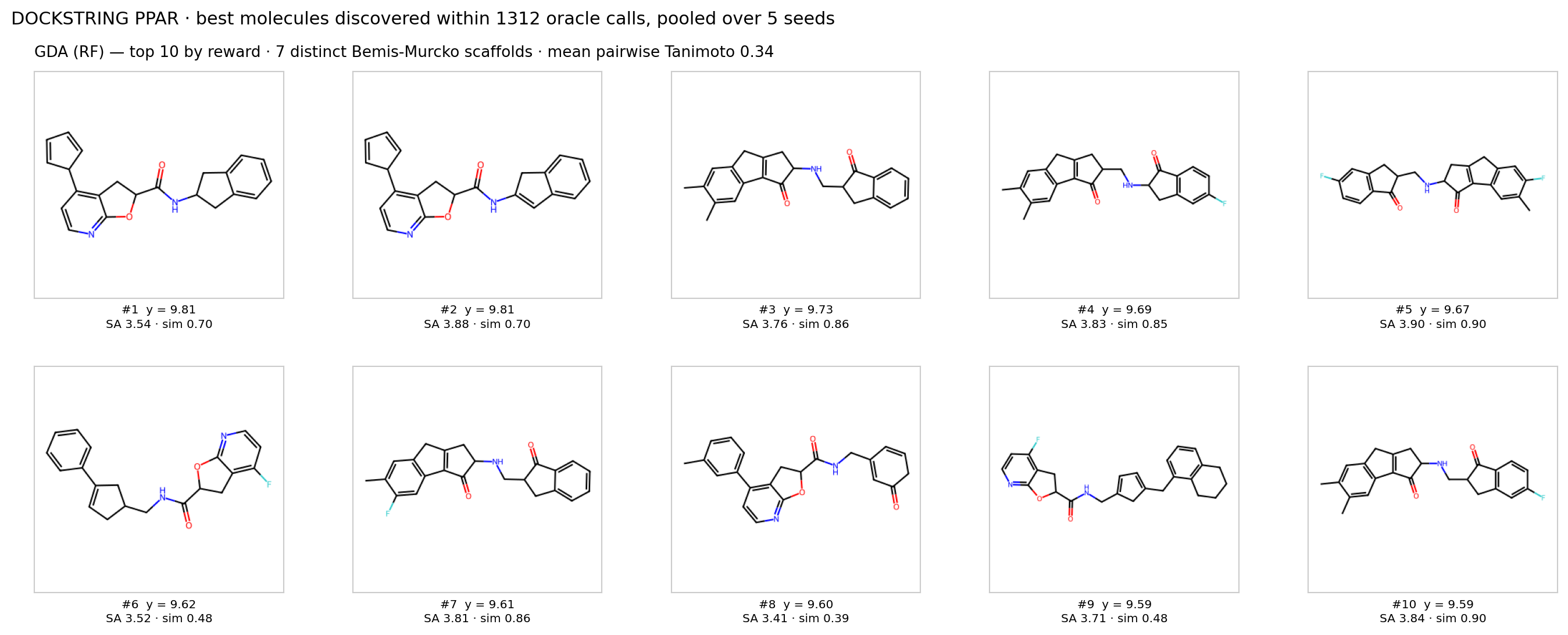}
\caption{PPAR: the ten highest reward distinct molecules found by GDA.}
\label{fig:struct-ppar}
\end{figure}

Figures~\ref{fig:struct-f2}--\ref{fig:struct-ppar} show the ten highest reward distinct canonical SMILES found by GDA on \textsc{DOCKSTRING} F2, JAK2, and PPAR, pooled across the five seeds. Each molecule is annotated with its reward, SA score and maximum Tanimoto similarity to another molecule in the same task's displayed set.

The sets contain $10$, $6$ and $7$ distinct Bemis--Murcko scaffolds for F2, JAK2 and PPAR, respectively, with mean pairwise similarities of $0.27$, $0.27$ and $0.34$. F2 has a different scaffold for each displayed molecule although some pairs remain similar by fingerprint. PPAR includes several close analogues alongside less similar structures. The structures illustrate variation among the highest scoring candidates. Distinct scaffold counts alone do not imply that the molecules are structurally unrelated.

\end{document}

%% file: math_commands.tex
\usepackage{amsmath,amsfonts,bm}

\def\eqref#1{equation~\ref{#1}}
\def\1{\bm{1}}

\DeclareMathAlphabet{\mathsfit}{\encodingdefault}{\sfdefault}{m}{sl}
\SetMathAlphabet{\mathsfit}{bold}{\encodingdefault}{\sfdefault}{bx}{n}